# The Shipwrecked Sailor's Challenge: 15 Questions that Spatial Mapping Theories Should Support

**Paria Mehrani**[*1,2] | **Markus D. Solbach**[*1,2] | **John K Tsotsos**[1,2]

[1] *Department of Electrical Engineering and Computer Science, York University, Ontario, Canada*
[2] *Center for Vision Research, York University, Ontario, Canada*
[*] *Denotes equal contribution to this work.*

## ABSTRACT

There is great interest recently in world models, specifically, the ways in which intelligent systems represent the external world and use that representation to reason, plan, act and affect real environments. It is the kind of intelligence that has been central to the animal world since its beginning. Tolman's seminal cognitive map had the same intent and has spawned a wealth of ideas. We examine here a spatial model-focussed literature on this topic, human, rodent, and machine, from a different vantage point than seen previously. We imagine a realistic scenario where no model or map of the spatial environment is available and consider the questions one might ask of a spatial map if one is truly lost. We pose 15 questions in a hypothetical yet realistic setting and examine 21 different spatial mapping system models to see how they might support their answers. These models were selected by whether they might be considered afferent-computable mapping architectures, i.e., consider how actual sensory inputs are used, such as vision or vestibular. Within that group, some are physically embodied and others are purely analytical or theoretical. Most proposals seem quite discipline-related and overall only do a fair job on this task (our main interest is in human mapping). Our intent was to identify gaps and directions for future research, and to this end we make several points. The creation of spatial maps seems insufficiently developed with most efforts emphasizing on use for navigation not on building and maintaining a map. How sensory information flows through the mapping system is mostly unaddressed. Suggestions for how this might be approached are made including ideas for how retinotopic visual scene representations might be transformed to three-dimensional maps, and how a sequence of proximal, transitional and distal map types might mediate the transition from retinotopic scene representations on their journey to memory.

## 1. Introduction

Humans, animals or embodied machine agents typically have purpose and they can be assumed to have been designed as rational agents: they develop models of their world and they behave in a manner that is purposeful and consistent with their models to achieve their goals. They exist as physical entities in some world and clearly need to understand where they are and how to interact with the world. This spatial understanding seems central and it is the theme of our review. Here we restrict our discussion to our shared 3D real world, with real people, real animals or real robotic agents, and with natural binocular vision as the primary sensor (in other words, our goals are human-centric while acknowledging the other possibilities). It is impossible to recount the literature on how each of human, animal or robot might achieve its purpose, but certainly, necessary elements are those of perceiving, recognizing and using a representation of where one is located and how that relates to the real world. How exactly this may be accomplished is not yet clear. Still, all of this feels very familiar to us, almost second nature in a very real sense. Consider this by way of illustration.

Long ago, in a remote area, a sailor wakes, bruised and battered, on a beach after a ferocious night of storms and high seas. Beside him, a small sailboat grounded on an unknown rocky shore, smashed with gear lost, an event that has happened countless times throughout history. He had no idea how long he might have been unconscious. Where am I? How did I get here? As the sailor stands and looks around, he wonders What am I looking at? Have I seen this before? Have I been here before? As memories are triggered by what he sees, so many remembered places seem alike. How can I be sure? The exhausted sailor notices a piece of his boat's wrecked rudder on the shore and moves to it. How do I pick this up? He sadly looks at it and drops it back to the sand. He looks up wondering What do I look at next? A short distance away is a line of trees. Where do I go next? Looking around he sees a seemingly manmade structure poking up through the trees. He decides the curious structure is his best choice. From where could I best look at this? He will clearly have to get closer which means moving through the forested area. He views the wreckage, sand, boulders and trees between him and that structure. How do I go there? He carefully places his feet along a path to move towards the trees in the direction of that structure. He crosses the beach and reaches the thickly wooded area. He takes a parting look at the shoreline. What should I remember? As he takes his first step into the forest he thinks How do I make sure can get back to here? He walks back to the beach, grabs that wrecked rudder and smashes it on the rocks and takes the pieces so he can leave a trail behind. He needs to return to the boat thinking there may be useful items remaining on the wrecked boat after all. He proceeds through the forest towards that odd structure...

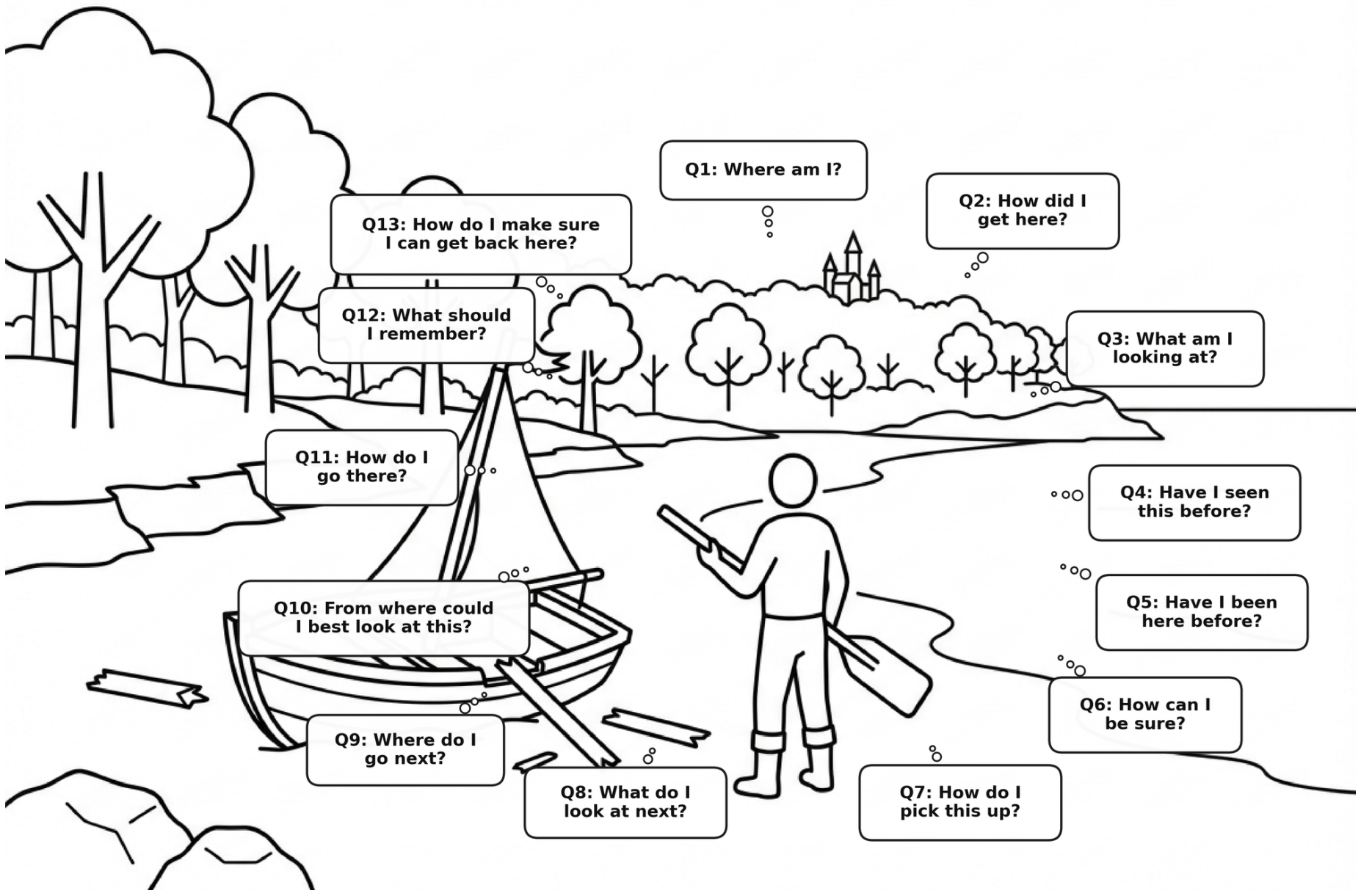

**Figure 1.** The 13 spatial mapping questions (Q1–Q13, arranged clockwise) arising from an agent awakening in an unfamiliar environment without an external frame of reference.

There is no need to continue this story, and although we wish our unlucky sailor a happy ending, the point we wish to make is that the questions in our sailor's mind are very natural ones. Figure 1 illustrates our hypothetical scenario. All readers of this article can easily relate, and we all have been in countless scenarios where our conscious (but also often unconscious) internal thoughts ask these and then act depending on the answers that arise. Not only for humans, but one can easily imagine animals needing to answer many of the same questions (in a form useful to each) or a humanoid robot needing to answer them for complex tasks[‡]. We summarize these below. They form a broad enough set to cover many everyday activities, but not necessarily all, and clearly not all needed for each activity. Nevertheless, they seem sufficiently broad to give existing ideas, theories and models an informative challenge.

**Q1** Where am I?

**Q2** How did I get here?

**Q3** What am I looking at?

**Q4** Have I seen this before?

**Q5** Have I been here before?

**Q6** How can I be sure?

**Q7** How do I pick this up?

**Q8** What do I look at next?

**Q9** Where do I go next?

**Q10** From where could I best look at this?

**Q11** How do I go there?

**Q12** What should I remember?

**Q13** How do I make sure can get back here?

It is not difficult to imagine that some sort of internal representation of the sailor's surroundings, his local space, must be involved among these thoughts, perhaps a map. If a map is indeed involved, then it must include answers to more questions.

**Q14** What does ‘here’ mean and where is ‘there’?

This refers to the need for an overall frame of reference. As there is none in this scenario, ‘here’ must be completely internal to the sailor. i.e., ‘here’ means ‘me’, and most likely some point internal to the head such as the intersection point of the head's axes of rotation or the cyclopean eye. Our sailor has only his body's natural tools to use with this frame of reference to determine ‘there’, his outward-looking sensors and his inwards-looking sensors. This list includes: binocular visual perception; binaural sound perception; proprioception to detect distinct kinesthetic parameters, such as joint position, movement, and load; the vestibular system for body orientation and to coordinate balance with movement; internal efferent copies of movement-producing signals generated by the motor system that can be combined with the (reafferent) sensory input that results from his movement, enabling a comparison of actual movement with desired. Importantly, the ability to integrate each of these tools so that they inform the brain in concert is critical. This means that all other questions involving locations or directions or distances can only be posed and answered relative to that internal frame of reference and using these internal tools.

[‡] For example, robots in the DARPA Grand Robotics Challenge 2012-2015, of the tasks assigned to the robots (Drive a utility vehicle at the site; Travel dismounted across rubble; Remove debris blocking an entryway; Open a door and enter a building; Climb an industrial ladder and traverse an industrial walkway; Use a tool to break through a concrete panel; Locate and close a valve near a leaking pipe; Connect a fire hose to a standpipe and turn on a valve) needed answers to all of these.

A second example of a missing element concerns the map itself. Its use, suggested by several of the questions, as a database which can be simply queried is straightforward. How is that representation maintained? How are its elements forgotten or abstracted? How can one of the above questions lead to changes in the map? Each movement might lead to new views, objects, new actions all which would impact the evolution of a spatial map. Even more basic, how is this map created in the first place? The answer would naturally be different for a newborn at first eye opening and for our sailor who opens his eyes with a head full of maps from past experiences to consider. The latter part is sufficiently difficult for our purposes and we leave the former, yet very intriguing, question for the future. We thus add one more question that also has the same quality as Q14, that is, it would not normally arise in one's natural train of thought in this circumstance but definitely plays a foundational role:

**Q15** How do I manage what I know?

Suppose we consider the existing literature on spatial mapping with these 15 questions in mind. Of course, other similar scenarios to our sailor's may provide other questions but they would include most or all these too. What we are asking is how do existing theories or models of spatial mapping, in human, animal or robotic agents, provide answers or at minimum, support the determination of answers, to these questions? By 'support,' we mean that a model explicitly represents the relevant spatial information and provides the representational structure or interface needed for a downstream cognitive or executive process to compute an answer without requiring the mapping architecture itself to implement the full decision or motor pipeline. The goal is to discover what good solutions exist and what directions of future research might be fruitful.

## 2. Spatial Maps for Intelligent Behavior

Neither our shipwrecked sailor nor any reader of this paper can introspect, access, query, or manipulate an internal brain map. We have no ability to inspect the coordinate space or coordinate values for what we see or do. We cannot communicate to others in terms of internal map coordinates nor can we evaluate any aspect of our world using some manifold such as Euclidean space. If these exist, we have no access to them for the purposes of direct analysis or communication. But how can they not exist? How would our sailor be able to step around the rocks, grasp the wreckage in the sand, lay the breadcrumbs on his path through the forest? There must be some internal representation.

Maps are symbolic depictions of interrelationships between things within a space. A familiar road map for driving, a world globe map, etc. are all man-made. They feature an orderly geometry, a coordinate system that uses numbers or coordinates to uniquely determine and standardize the positions of map elements on a manifold such as Euclidean space. The space has an origin which is the center of this geometry. These coordinates are then used to encode spatial relationships among map elements and to compute quantities of interest among map elements. Maps enable the codification, communication, and interpretation of the space in our world in which we exist.

The spatial map literature is far too broad to summarize and intersects with the literature of multiple sensory systems, brain mechanisms and computational methods, which makes the related research areas enormous. However, one sees that spatial mapping has been approached as a set of related but not so separable problems: Building a spatial map, navigating using a spatial map, and maintaining a spatial map. The first concerns the mechanisms and dynamics that allow an agent, whether it be an animal or robot, to construct a map when encountering a novel environment. The second assumes an established map in hand and focuses on how an agent navigates within it, with or without a specific goal. Finally, during navigation, the agent may update the existing map if needed. Updates might involve additions of new, previously unseen material, corrections to existing representations on the detection of errors or inconsistencies, forgetting material if needed, re-organization of representations and other similar actions. More generally, issues such as memory management, level of representational detail, and connections to other components of an agent are also important.

Although one might think that such a sensible problem decomposition might permit an orderly review of the literature, it seems unhelpful here. The reason stems from whether or not a representational reference frame is known or is being created. In the same way that the sailor selected his shipwreck as the origin of a frame of reference for his trail of rudder pieces, any agent requires such a frame.

Cognitive scientists as well as roboticists have commonly used two kinds of representational frameworks: egocentric and allocentric. The definitions of each have been discussed many times[29,129]. Allocentric maps (or world-centered) represent positions of objects, landmarks, and places and their interrelationships encoded in relation to a framework external to the agent and have a metric Euclidean structure. The use of a single coordinate system affords long-term memory for the spatial relationships between places. On the other hand, an egocentric map encodes self-to-object distances and directions in which the agent might move, or bearings, and are coded independently of the global layout of the environment. The origin is internal to the agent and might be a center of mass of the body, or of the head, or even of the eyes. Allocentric navigation relies on spatial memory of the landmark locations and the allocentric spatial relationships they specify, typically visually acquired. Egocentric maps involve tracking transient egocentric (self-to-object) representations of surrounding locations based on signals generated by self-motion, such as vestibular (inertial) and proprioceptive cues, optic or acoustic flow, and efferent copies of movement commands, all in relation to the internal origin. Our sailor dynamically explores, traverses, manipulates his environment emphasizing that any map he uses is a dynamic one.

From our vantage point, most research focuses on navigation rather than map building. In the animal studies covered in our review, experiments typically take place after animals have undergone training in the environment, meaning the map is already in place. Very little work directly addresses how the spatial map itself is constructed. Aside from early work by O’Keefe & Dostrovsky in the 1970's and a few others proposing how allocentric frames might emerge, most research has examined neural representations only after the map is established. This suggests that the problem of “how spatial maps are built” remains relatively underexplored and presents a promising area for both biological and computational research.

This review will proceed by first elaborating and contextualizing our shipwrecked sailor's questions. Each question is then addressed in the same order seeking answers from each of the literatures on animals, humans, modeling, and computation including robotics. Although these literatures are very broad, we have identified a small set of papers that focus on models or theories which will form the core of this review. We aim to discover the gaps in current understanding, experimental and computational, that may provide direction for future research.

The set of questions posed by our sailor provides a compelling, cognitively-grounded framework for evaluating spatial mapping models. They move beyond simple localization to probe the dynamic, inferential, and goal-directed nature of biological spatial cognition. We begin by adding context.

**Where am I?** — This question requires the agent’s ability to determine its position within an established frame of reference. In neuroscience, this is the principal function of the cognitive map, a mental representation of the spatial environment first proposed by Tolman[7]. A model must be able to correlate sensory input with its internal map to answer this question. Modern methods for this correlation seem available; the main questions then are where does this frame of reference come from, how is it represented, how is it accessed and used, and how is it maintained for an active agent in a real 3D dynamic world?

**How did I get here?** — This question probes the agent’s ability to reconstruct its trajectory. This is not simply a memory lookup but relies on the process of path integration (or dead reckoning), where an agent continuously integrates its own self-motion cues (i.e., speed, direction, turns) to track its position relative to a starting point. Answering this question demonstrates that the agent’s map is not just a static snapshot but a dynamic record of its movement through space. The sailor's question, however, highlights an additional aspect of the question. This is not just a matter of re-tracing an encoded path, rather, there is also the element of reasoning about what may have occurred during gaps in encoding that would lead to the current state. Thus, a model of space must support such search and as well as inference.

**What am I looking at?** — This requires the agent to identify objects in its sensory field. In visual neuroscience, this is largely attributed to the ventral stream (the “what” pathway), which processes object identity 2. For a spatial agent, recognizing an object as a “tree” versus a “rock” is key to identifying it as a potential landmark. Computationally, very good methods exist for such object identification. However, our sailor likely is seeking not only the identity of each individual item in the line of sight but rather the characteristics of the whole scene that surrounds him, object identities, spatial relationships among objects, identity of the scene, sizes, colors and shapes of objects or groups of objects, spatial relationships among aspects of the scene and himself, and so forth. There is much more that is seen than object identity and a representation of space must support not only the computation of these but also their representation.

**Have I seen this before?** — This question assesses the agent’s capacity for recognition memory, specifically the ability to distinguish a novel stimulus from a familiar one. This is distinct from identifying what an object is (categorization) and is a foundational step for building a stable map. An agent must be able to re-identify the same landmark across different encounters to use it reliably for navigation. For an autonomous agent, a robust “familiarity detector” is crucial for deciding whether a new observation is used to correct its current position (if familiar) or to extend its map (if novel).

**Have I been here before?** — This question arises because, if answered in the positive, it allows our sailor to bring to bear everything he recalls about this place that might be helpful to his current circumstances. Actual location, spatial orientation of where to find help, environmental characteristics about weather, human habitation, food, water, and more that would assist him out of his predicament. A spatial representation should support search for the reply to this question and to these motivating needs. In robotics, there is a similar problem known as loop closure. Its solution is a critical capability for correcting the inevitable drift that accumulates from path integration. Recognizing a previously visited place allows an agent to “close the loop,” snapping its estimated trajectory into alignment with its past experiences and creating a globally consistent map. In robotics, loop closure problem is essential in SLAM (Simultaneous Localization and Mapping) algorithms for building large-scale, accurate maps. In both robotic and biological agents, this involves matching current visual input to stored representations of known places. Our sailor needs the extension of loop closure into long term memory locations where alignment with a trajectory in SLAM fashion cannot be accomplished but the loop still can be closed.

**How can I be sure?** — As a sailor, our unfortunate friend has been on a great many beaches, has seen many rock-strewn coastlines, and has observed the enormous variety of forested shores and all of these have a place in his memory. Some well and fully represented but most likely just dim memories. This question moves beyond a single point-estimate of location to assess the agent’s representation of uncertainty. An answer to this question entails the process by which comparisons of what is being observed to everything that is in memory are made and how comparisons are evaluated, balanced and ranked. What could be the threshold for sufficient certainty to permit an answer to the question? Is the answer dependent on the next action of the agent and the agent's risk aversion status?

**How do I pick this up?** — This question is just one example of how a spatial representation needs to support action beyond locomotion. Active agents not only move through their world but also manipulate their world. This means the spatial representation must support sufficient detail for determination of grasp, force, agent pose and the goal of manipulation as well as support the multiple viewpoints usually required for any manipulation along with the respective updates to the representation. This requires the agent to determine the position and orientation of a perceived object relative to its own body.

**What do I look at next?** — This addresses the agent’s ability to plan its sensory acquisition. Instead of processing a full 360° view at all times, animals and humans make strategic movements of their eyes (saccades) and head to focus on salient, informative or useful parts of the scene. A successful model should be able to direct its "gaze" to areas that will best resolve its location uncertainty, resolve any object or scene identity questions, determine spatial relationships across a scene, and more generally to advance its goals.

**Where do I go next?** — This is a different aspect of planning, how an agent determines where its next physical location should be. This may even be required without some ultimate destination, as in the case of our sailor who simply needs to find a way to save himself. A spatial representation must support this search by representing options not only of visible physical locations but perhaps also beyond and with potential utility of each and reachability of each so that choices can be made. In robotics, this is the core problem of motion planning, which seeks to find a valid and optimal path through a known map. An agent needs to also select the goal in the first place. A spatial representation must both support path planning but also goal determination. There is no source on this island to provide the goal.

**From where could I best look at this?** — This makes explicit a dimension of vision not sufficiently considered, namely, viewpoint. All vision is performed from a viewing position and eye/head pose that has a geometric relationship to the point of fixation and its choice matters. All viewing positions are not equivalent and most might not even satisfy the purpose of viewing that location. A spatial map must support this choice of viewpoint by enabling a search through the available alternatives from both a visibility and reachability perspective.

**How do I go there?** — The planning of a path to a desired location is a third aspect of planning. An agent would expect a spatial representation to support a search through the space of possible pathways, enabling choices depending on difficulty of terrain, obstacles, cost of traversal, and likelihood of success. As above, it seems too much to expect a spatial representation to encode all of this; however, it is important for it to support the computation of each by providing the basic information about objects and spatial relations.

**What should I remember?** — This expansive question addresses many inter-related issues: what is remembered; in what detail is a memory stored; how is that detail represented; how is a memory maintained over time; for how much time is it maintained; how is a memory forgotten; how is each memory related to past memories and indeed to the spatial map as a whole; what is the role of attention in determining answers to the previous questions; is there a capacity limit to memory; and likely more. Our sailor somehow must answer these instinctively (we cannot introspect about such processes and are mostly unaware that they are occurring) and then balance all the relevant factors in order choose a course of action, i.e., the selection of what to remember.

**How do I make sure I can get back to the beach?** — The breadcrumbs the sailor lays down so that he can re-trace his steps is an instance of how an agent can change the environment and that a spatial map should adapt to the changes. The actions of the agent must be appropriately integrated into the spatial map so they can be found and used at a later time.

**What does ‘here’ mean and where is ‘there’?** — ‘Here’ refers to the sailor's frame of reference. In his setting there is no external frame (such as might be provided by GPS) and any frame must arise internally. ‘There’ refers to any point in his environment that is not ‘here’ and he must be able to spatially relate ‘there’ to ‘here’ in a usable fashion. ‘Here’ must be completely internal to the sailor. i.e., ‘here’ means ‘me’, and most likely some point internal to the head such as the intersection point of the head's axes of rotation or the cyclopean eye. This means that all other questions involving locations or directions or distances can only be posed and answered relative to that internal frame of reference. Many models employ externally imposed frames of reference and then develop their theory, and these seem of lesser interest since they cannot help our shipwrecked sailor. This question must be answered using internally generated structure.

**How do I manage what I know?** — How is a spatial map maintained? How are its elements forgotten or abstracted? How can one of the above questions lead to changes in the map? Each movement might lead to new views, objects, new actions all which would impact the evolution of a spatial map. Even more basic, how is this map created in the first place? On waking, our sailor opens his eyes with a head full of maps from past experiences to consider and processes what is seen in that context initially. In the unknown environment, what is seen must form the basis for a new map, every subsequent action contributes small additions to that map, every addition to the map might trigger the need to abstract or even forget in order to keep the map manageable, within resource constraints or consistency requirements, etc.

Having established the rationale for this set of questions, we suggest that they form a robust, cognitively plausible benchmark for evaluating any model of spatial mapping. They demand a system that does not just create a map, but actively uses it to perceive, act, and learn in a continuous loop. The sailor’s narrative systematically deconstructs the complex process of spatial reasoning into a set of fundamental inquiries. We address these questions seeking answers from each of the literatures on animals, humans, modeling, and computation including robotics. In other words, we ask each question of each literature and model and report on how they seem to respond. In each case, it seems unreasonable to make a spatial mapping theory responsible for all the computation these questions demand. Rather, we seek to understand how each specific theory supports those computations. For example, if a particular theory has no capacity to connect its map to a long term memory component, then it cannot support questions requiring that connection. Figure 16 provides a visual summary of the key 21 papers from the three core cognitive domains that we have considered and the core results of our survey. The remainder of the paper will provide detail.

The questions of our shipwrecked sailor have been asked by scientists in several disciplines over decades of research. How physical space is perceived, understood, mapped, remembered, used and maintained form the basic lines of inquiry in cognitive science, artificial intelligence, robotics, computer vision and even philosophy. Our goal in this review is to examine some of the many efforts, restricting them to those focused on those with biologically-relevant goals, and see how they might illuminate the process by which these questions are answered.

Finally, because spatial mapping research historically centered on rodent studies, our review of animal research spans both rodents and primates. However, it is imperative to emphasize that primate spatial mapping is not simply an extension of the rodent model. Unlike rodents, primates possess an advanced and complex visual system that provides rich sensory information, which they utilize for spatial mapping and navigation. As a result, primate spatial representations are shaped by this visual system and informed by visual cues from the surrounding environment[1–4] and supporting a strategy of visual information gathering rather than relying on physical navigation through the environment like rodents[5].

## 3. Q1: Where am I?

O'Keefe and Dostrovsky's[6] discovery of place cells in the rat Hippocampus (HC) cemented neural correlates of Tolman's[7] cognitive maps. Subsequent findings solidified Tolman's conviction that “in the course of learning, something like a field map of the environment gets established in the rat's brain.” It is now presumed that the field map of the environment, called a spatial map, is manifested in the population of place cells in the rat hippocampus. Each place cell is strongly activated when the animal enters a specific position in the environment called a place field. Hippocampal place fields span the spatial environment, giving rise to an allocentric internal representation that allows the animal to self-localize. A critical gateway to place cells lies outside the hippocampus, within the entorhinal cortex (EC). Specifically, the medial EC houses grid cells that are known as the source of place signal outside the HC[8]. Like place cells, the spatial field of grid neurons spans the entire environment, but with fields that form a periodic hexagonal structure varying in phase, scale, and orientation. It is postulated that the varying scales of these grid cells[9] give rise to the metric, allocentric representations found in place cells[10]. Together with conjunctive encodings of grid × head direction, speed, and border cells[11,12], the medial EC provides the comprehensive information required for allocentric self-localization.

While rodents primarily build these maps through physical exploration due to their relatively poor vision[13], primates utilize highly advanced visual systems to visually explore their environments[5]. Consequently, the primate brain features spatial view cells in the HC and lateral prefrontal cortex (PFC), which encode the specific parts of space the primate is observing[3,4,5,13–15]. These cells, activated by both visual and physical exploration, facilitate self-localization in primates[14]. Similar to rodents, the primate EC also hosts grid-like cells[16] that contribute to these allocentric hippocampal representations[17].

Drawing directly from these biological underpinnings, afferent-computable architectures attempt to replicate this localization capacity. With the exceptions of Cueva & Wei[18] and Pettersen et al.[19] whose models diverge from strict cellular mimicry and instead yield a direct Cartesian position for the agent, almost all surveyed afferent-computable methods represent place cells[20–29]. Among these approaches, Rolls[29] explicitly models primate spatial view cells. Some of these models also incorporate grid cells[20,22–26]. Regardless of their level of detail, all these models equip the agent with self-localization capabilities by virtue of representing place cells.

The necessity of answering this exact question, namely determining an agent's position and orientation within its surroundings, is also the foundational challenge that SLAM[30] was engineered to solve. It is best exemplified in robotics by the classic “kidnapped robot problem”[31]. Classical and probabilistic SLAM frameworks[32,33] localize the agent through mathematical filtering using Extended Kalman Filters or particle filter distributions, while graph-based approaches[34] represent current and historical poses as discrete nodes within an optimized spatial graph. Modern visual frameworks either derive pose by processing visual features through Convolutional Neural Networks (CNNs)[35] or filter the visual stream to pass only salient landmarks to an underlying metric SLAM engine[36]. Bridging the robotic and biological divide, biologically-inspired systems such as RatSLAM[37], NeuroSLAM[38], and BatSLAM[39] achieve localization via continuous attractor networks driven by visual templates or biomimetic sonar, whereas BrainSLAM[40] directly decodes neural population activity from a live rat's brain. While these biologically inspired attractor frameworks can be interpreted as leaning towards the same local, view-anchored spatial coding observed in biological systems, none of the surveyed SLAM paradigms are exactly the same as biological self-localization, as they ultimately localize the agent within an explicitly constructed global metric or topological frame rather than an entirely internal, egocentric geometry.

Figure 2 summarizes how each of the papers we considered may be categorized as to whether it supports this first question. Such a figure will be given for each subsequent question, and these will all be unified in a final figure. There is a colored square with citation for each paper we considered. The caption provides the explanation of color coding.

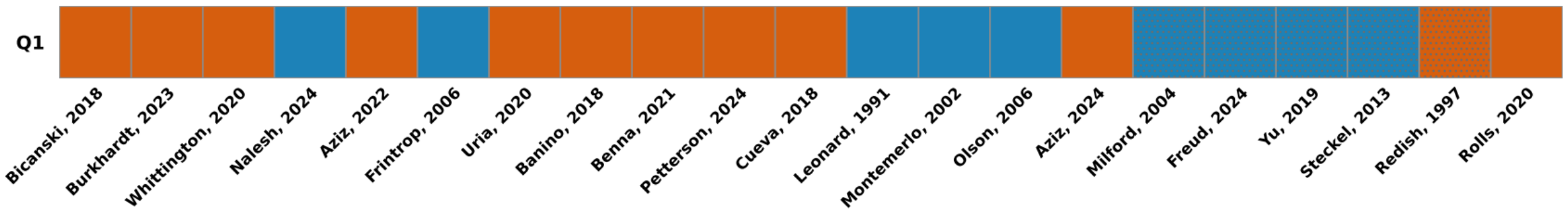

**Figure 2.** Model coverage for Q1. Each reviewed paper is represented by a square. If the square is colorless, this means that the paper does not generally support the answering of a particular question. If the square is colored, it means the paper does support the question, and its color codes the type of model the paper describes. The afferent-computable and SLAM papers have orange and blue cell fillings, respectively. The models with gray dots in their respective cells represent those without reliance on an external coordinate system; solid colors mean the model is developed by assuming an externally provided coordinate system. This caption applies to all subsequent figures of this type and will not be repeated.

## 4. Q2: How Did I Get Here?

This question may be considered at different levels of abstraction. The sailor is more likely asking about the larger scale actions that brought him to this location. However, he may also be interested in his fine-scale trajectory, in SLAM-like detail. The SLAM solutions operate at the level of actual trajectory but the question in its more abstract sense also needs an answer to what sequence of events over the past days (or longer) led to the current location. The answer relies on more than SLAM and brings memory and hypothetical reasoning into play; these are not well covered by current literature.

On the rodent side, trajectory may be reconstructed through a process known as path integration. As rodents move, locomotion signals continuously update their position, consequently activating corresponding place cells for the new location. This mechanism incorporates vestibular information and proprioceptive efference copies (see[41] for a review), which convey the speed and direction of motion encoded in speed[42] and head direction cells[43–46]. Through this continuous integration, rodents can effectively relate their past, present, and future positions (see also[13]).

In primates, vision, vestibular and proprioceptive senses interact closely to enable path integration in these species. Specifically, whole-body motion encodings in the HC[47] and head direction representations[48,49] combine with rich visual cues to relate past, current, and future positions. Recent evidence highlights that these vestibular and proprioceptive inputs directly affect the tuning of neurons in the HC[50,51], emphasizing the necessity of studying primate spatial mapping under conditions where subjects can freely and physically explore their environment.

Translating this biological tracking into afferent-computable models reveals a spectrum of capabilities. Not all afferent-computable models incorporate path integration mechanisms[29]; those lacking this feature have no notion of how the agent navigated from a previously visited location to a new one, rendering them incapable of relating chronological spatial states. Among the models that do account for path integration, some[27], strictly utilize path integration outcomes as direct inputs to the model. Others employ velocity information to compute head direction (HD) either through mechanistic algorithms[20,21,28] or via diverse learning approaches[19,22–26]. In short, afferent-computable models fall short to formulate and incorporate the tight link between visual, vestibular and proprioceptive senses to achieve path integration as observed in primates.

In contrast to the varied coverage among the neurocomputational models above, SLAM systems inherently and universally address this requirement, as tracking an agent's movement over time is the fundamental bedrock of the mapping process. Classical and probabilistic frameworks[32,33] compute the trajectory mathematically by relying on continuous sensor odometry within a probabilistic filter, whereas graph-based approaches[34] explicitly store movement history as a traversable chain of historical poses connected by spatial edges. Biologically-inspired systems such as RatSLAM[37] and NeuroSLAM[38] track trajectories through continuous shifts within their pose cell or attractor networks; similarly, BatSLAM[39] combines physical odometry with echolocation feedback, and BrainSLAM[40] extracts the trajectory directly from decoded neural data streams. Modern visual frameworks maintain continuous odometry while abstracting the underlying mechanics, either generating an implicit neural odometry via deep networks[35] or delegating trajectory tracking to an underlying metric SLAM engine[36]. Ultimately, while biological agents use inference to reason about unrecorded gaps in their journey, SLAM maintains an unbroken, calculated chain to document its path. Graph-based pose chains and attractor-driven pose shifts can be interpreted as leaning towards the same action-mediated transitions that link successive views in biological navigation; however, they are not exactly the same, as SLAM relies on engineered odometry rather than integrating visual egomotion with biological vestibular and proprioceptive streams. See Figure 3.

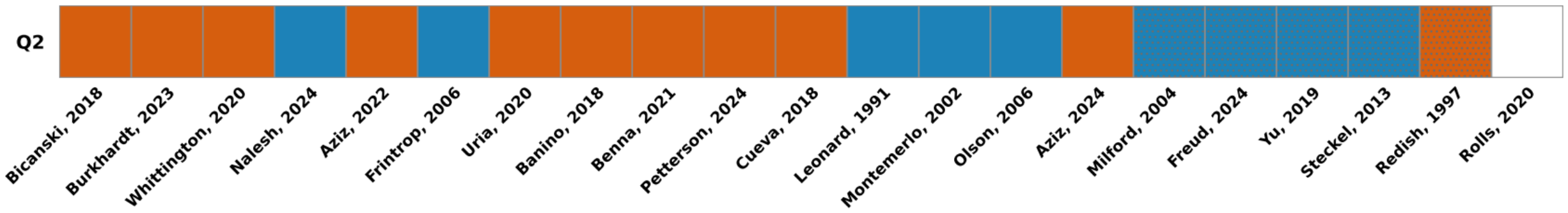

**Figure 3.** Model coverage for Q2.

## 5. Q3: What am I looking at?

Answering the question of “What am I looking at?” fundamentally depends on the sensory, specifically visual, input provided to the spatial mapping and navigation system. In rodents, Deshmukh et al.[52] identified the lateral EC as a sensory input gate to the HC, discovering place-like object cells that are responsive to visual properties, as well as the location of and distance to objects. In primates, with a more sophisticated visual system and HC at top of this visual hierarchy[53], this visual mapping is even more specialized and characterized by high levels of object representation abstraction. Piza et al.[5] found mixed spatial view cells in the primate HC, while Rolls et al.[54] reported that object representations are manifested in primate object-spatial-view neurons. Analogous to rodent object-place cells, these primate neurons combine object representations with spatial views rather than mere place fields.

When translating these biological mechanisms into afferent-computable architectures, the ability to explicitly determine what the agent is looking at is frequently neglected[18,19,23,24,27,29]. In other frameworks, object identity is simply hard-coded and passed directly to the model as an oracle input[22,28], or it is implicitly learned through various deep neural architectures[20,25,26]. While models in the latter category possess object representations, they critically lack dedicated object recognition modules required to actively answer this question. Only Burkhardt et al.[21] explicitly model a visual hierarchy to process visual input for recognition. However, their simulated visual network, consisting of color- and edge-selective neurons in V1 that map directly to V4/IT cells learned via convolution and one-shot learning, remains too simplistic to encompass the vast intricacies of the primate visual system needed for true object detection and recognition at the appropriate level of abstraction.

In contrast, traditional SLAM systems[32–34] largely ignore this question altogether, creating purely geometric maps designed for localization without identifying or understanding objects in the environment. Attentional SLAM[36] similarly bypasses semantic recognition, using visual saliency solely to extract visually distinctive landmarks without classifying what those objects are. Biologically-inspired frameworks likewise abstract away discrete object identity, relying instead on low-resolution visual appearance templates in RatSLAM[37] and NeuroSLAM[38], acoustic sonar signatures in BatSLAM[39], or decoded neural population activity in BrainSLAM[40]. Modern learning-based SLAM[35] has begun to bridge this gap by leveraging deep learning to annotate spatial maps with discrete object labels and track stable semantic features. Although this semantic annotation can be interpreted as leaning loosely towards the same goal of binding object identity to spatial representations, it is not exactly the same as biological scene perception, because visual SLAM pipelines process uniform camera frames rather than replicating foveated, fixation-driven sampling and depth-dependent perceptual fidelity. See Figure 4.

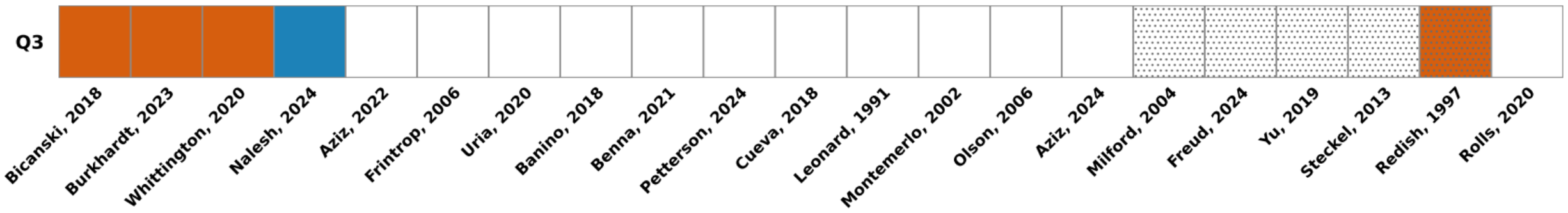

**Figure 4.** Model coverage for Q3.

## 6. Q4 & Q5: Have I Seen This Before? Have I Been Here Before?

Determining whether a specific place or object has been previously encountered relies on robust memory encodings within the brain's spatial network. In rodents, hippocampal place cells specifically encode memories of past visited locations[55] and objects[56], directly supporting this recognition capacity. Furthermore, object-trace cells in the lateral EC respond to object-place associations retrieved from memory[56]. This associative interaction can potentially result in place cell firings for a memory-retrieved scene triggered merely by an imagined object or landmark[57].

The primate spatial mapping system benefits from a more visually dominant architecture, utilizing spatial-view and object-spatial-view cells[54]. These specialized cells in the primate HC endow the agent with the distinct ability to determine if a specific object or spatial view was previously visited, connecting what I see with where I am. Because object-spatial-view cells functionally tie together object and place, they can be dynamically activated by partial cues, such as internal representations for an imagined object[54] (see Rolls & Wirth[58] for a review).

Transitioning to artificial architectures, all surveyed afferent-computable models learn place cell[20–29] or positional[18,19] encodings; therefore, by virtue of activating these specific encodings, they inherently possess a mechanism to determine if a place was visited before. Essentially, these learned place encodings act as stored memory representations for previously visited places. Similarly, models that incorporate encodings of objects and landmarks, whether through learned representations[21,23,25,26] or hard-coded inputs[20,22,28], store these environmental features within their system. Importantly, however, even though strong activation of these learned representations could potentially indicate a previous encounter with an object or landmark, the further processing steps required to functionally recognize that entity are not necessarily implemented. Furthermore, several models[18,19,24,27,29] lack visual inputs entirely and therefore do not account for object or landmark encodings at all.

In robotic frameworks, the ability to recognize previously visited locations (Q5) is not merely an emergent memory property, but a fundamental operational requirement known as *loop closure*, which is critical for correcting accumulated path-integration drift. Across classical, graph-based, and visual SLAM[32–36], re-encountering a familiar landmark or scene snaps the current spatial representation back into global alignment. Biologically-inspired SLAM systems mimic this place recognition explicitly: RatSLAM[37] and NeuroSLAM[38] trigger associated “local view” modules when encountering a known visual cue, BatSLAM[39] matches incoming acoustic sonar templates to stored echoes, and BrainSLAM[40] directly decodes a familiarity signal from raw biological neural data. However, none of the surveyed SLAM systems[32–40] natively address Q4 (*Have I seen this before?*) at the level of discrete object-familiarity recognition: even when visual or semantic features are tracked, they are matched strictly to support place recognition and pose alignment rather than to maintain an independent recognition memory for individual objects across novel contexts. Robotic loop closure can be interpreted as similar to the biological requirement of linking current views to past spatial memories, confirming that view correspondence is computationally feasible. Nevertheless, it is not the same: SLAM loop closure relies predominantly on direct image or feature matching, whereas biological memory requires compact, hierarchically abstracted representations to index places within strict neural storage and timing constraints. See Figure 5.

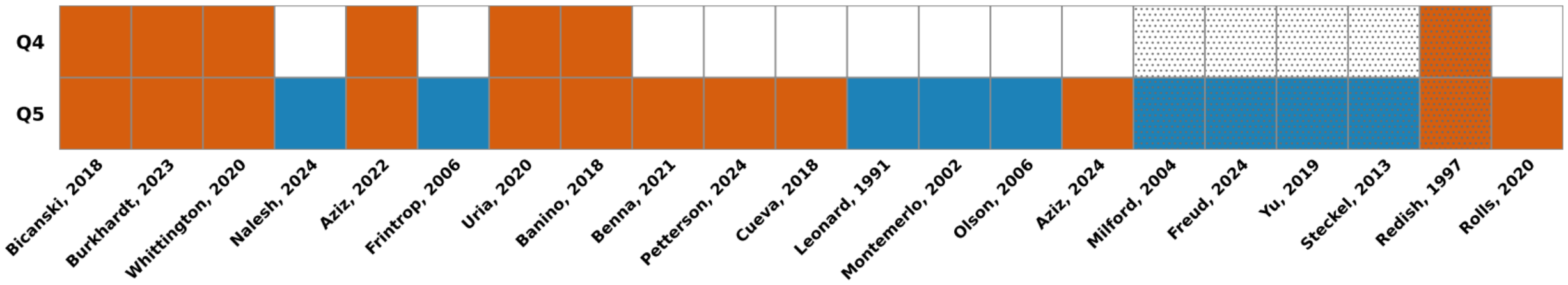

**Figure 5.** Model coverage for Q4 and Q5.

## 7. Q6: How Can I Be Sure?

When facing ambiguity during navigation, both rodents and primates employ active information-seeking strategies to reduce uncertainty. Incoming sensory observations are continuously evaluated against memory priors within hippocampal and entorhinal networks via pattern separation and completion[28,29]. The resulting expected and unexpected uncertainty, signaled through neuromodulation[38], triggers this information-seeking behavior. Behaviorally, this manifests in rodents pausing to perform head movements at decision-making points[59], whereas primates rely heavily on visual exploration to resolve their spatial uncertainty[5,49,60].

In afferent-computable models, this uncertainty is typically represented implicitly by the neural firing strength maintained within an attractor network or a Recurrent Neural Network (RNN), which serves as a functional generalization of attractor architectures[18,19,22]. Many lack explicit mechanisms for handling uncertainty altogether[23,24,27–29]. Among the surveyed afferent-computable approaches, Uria et al.[25] and Banino et al.[26] incorporate visual inputs roughly 5% of the time to recalibrate spatial firing patterns with sensory cues. Furthermore, Bicanski & Burgess[20] and Burkhardt et al.[21] implement both top-down and bottom-up mechanisms, transforming representations through an attractor network. This specific architecture explicitly demonstrates how sensory-driven bottom-up signals interact with top-down allocentric spatial representations to resolve spatial uncertainty.

While the neurocomputational models above rely on network dynamics and firing rates to implicitly balance confidence and doubt, robotic SLAM frameworks require continuous, formalized quantification of error, making uncertainty management a foundational component of SLAM. Classical and probabilistic frameworks[32,33] quantify uncertainty mathematically via covariance matrices or particle probability distributions, while graph-based approaches[34] manage certainty by algorithmically minimizing error across the entire pose graph during loop closures. Biologically-inspired models[37–39] derive certainty from the stabilization dynamics of continuous attractor networks as incoming cues match stored templates, and BrainSLAM[40] relies directly on the clarity of decoded neural firing patterns. Modern visual frameworks either minimize positional uncertainty through ongoing neural network weight optimization[35] or defer certainty computation to an underlying metric SLAM engine[36]. While the attractor stabilization in biologically inspired SLAM can be interpreted as leaning towards the same implicit confidence dynamics seen in biological networks, none of these SLAM approaches are the same as biological uncertainty resolution, as SLAM prioritizes explicit mathematical error minimization over flexible, task-dependent heuristics. See Figure 6.

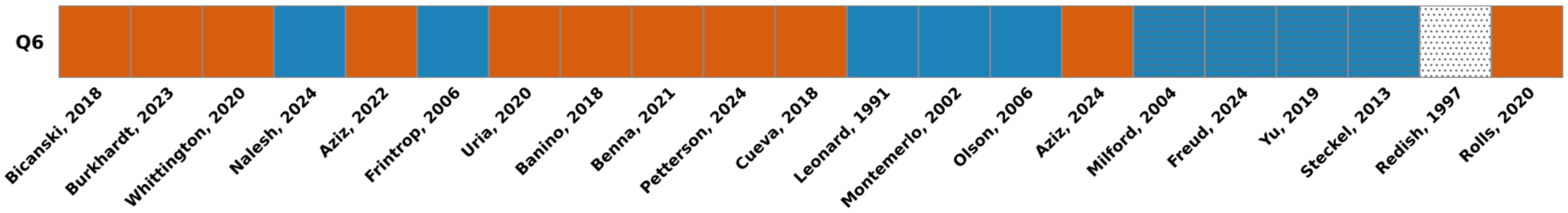

**Figure 6.** Model coverage for Q6.

## 8. Q7: How Do I Pick This Up?

The ability to manipulate objects requires a highly detailed understanding of the environment. In both rodents and primates, object representations within spatial mapping networks have been widely reported[52,54,61]. These representations successfully encode the precise location and distance of objects relative to the animal. Nonetheless, it is worth noting that in highly visual primates, these spatial encodings are significantly more visually elaborate compared to those of rodents, integrating complex structural features and orientations to support dexterous interaction[58].

Despite these biological capabilities, current afferent-computable architectures do not support action beyond simple locomotion, largely because they lack the detailed spatial and object representations such tasks demand. Object representations within these frameworks are either entirely absent[18,19,24,27,29] or provided simply as hard-coded inputs[20,22,28]. Even the models that do incorporate learned object representations[21,23,25,26] rely on coarse encodings that lack the granularity needed for true physical manipulation.

This functional limitation applies equally to the surveyed SLAM approaches, which do not natively support physical manipulation because their maps are engineered primarily for large-scale navigation. Classical and graph-based systems[32–34] generate sparse, stochastic, or constraint-based maps that lack the dense surface geometry needed to compute grasp points. Biologically-inspired models intentionally abstract the environment even further for broad navigation, discarding 3D egocentric object-pose relations in favor of low-resolution visual templates[37,38], acoustic sonar signatures[39], or decoded neural activity[40]. Even visually advanced frameworks fall short: learning-based SLAM[35] provides semantic labels without exact geometric boundaries for grasping, and attentional SLAM[36] filters out dense local geometry to retain only salient landmarks. Consequently, none of the surveyed SLAM paradigms are the same as, or even leaning towards, biological near-field spatial representations, which must explicitly encode high-accuracy local depth relative to the observer's body to support immediate physical interaction. See Figure 7.

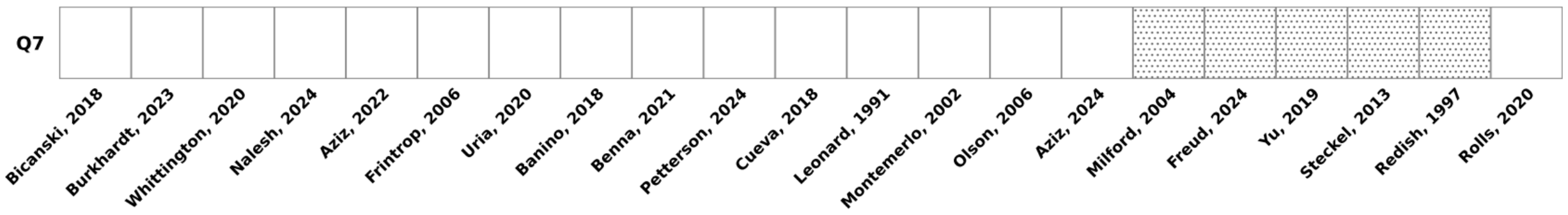

**Figure 7.** Model coverage for Q7.

## 9. Q8: What Do I Look at Next?

In rodents, these goals and cognitive demands dictate the next object of focus through direct interactions between the hippocampus (HC) and prefrontal areas[62]. Hippocampal replay of place cells and goal trajectory information conveyed in prefrontal areas enable choosing how the next thing or place is viewed. Primates, by contrast, rely heavily on their unique strategy of visual exploration to determine the next place or thing of interest[5]. In these highly visual animals, visual attention serves as the primary guide for selecting the what and where of sensory information to acquire next. Gaze position and saccade direction cells as well as interactions between HC and PFC conveying goals and task demands[62,63] guide what to look at next and how to look at the next thing or place.

Most surveyed spatial mapping architectures[18,19,22–24,27–29], including the vast majority of SLAM systems, lack the inherent mechanisms to determine what to look at next or how to direct their gaze. While a few models have incorporated visual attention[20,21,36], these implementations remain overly simplistic. For instance, one advanced simulation models only a single eye for the agent with no depth perception; although it models saccades, it omits head movement entirely. Furthermore, even in agents trained via Reinforcement Learning (RL), the action spaces determined by the RL component typically govern physical locomotion rather than making strategic decisions within the visual domain to direct sensory focus[25,26]. Within SLAM specifically, attentional SLAM[36] can be interpreted as leaning slightly towards selective visual processing, but it is not the same as active gaze control: it applies visual saliency solely as a passive front-end filter on incoming camera frames rather than steering the sensor to execute the targeted, foveal fixations characteristic of primate visual exploration. See Figure 8.

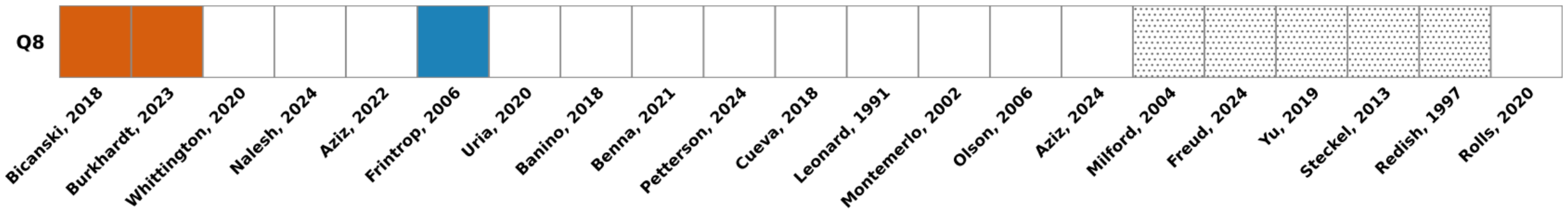

**Figure 8.** Model coverage for Q8.

## 10. Q9: Where Do I Go Next?

In rodents, cognitive and navigational demands dictate the next physical location to visit, a process facilitated by an interactive network between the hippocampus and prefrontal areas[62]. By relaying goal trajectory information via the prefrontal cortex and utilizing the sequential replay of HC place cells, the animal determines the what, where, and how for its next destination. Primates, equipped with highly advanced visual systems and attentional mechanisms, can employ a more specialized strategy: they are able to visually explore a location of interest before, or even instead of, physically navigating there. Specifically, Piza et al.[5] observed that primates “make frequent stops, during which they execute sequences of rapid head-gaze movements toward locations of interest.” Furthermore, cognitive demands and goals[63] relayed through reciprocal connections between the HC and PFC influence their choice of the next place to visit[62].

In stark contrast, most afferent-computable models lack the intrinsic mechanisms required to autonomously select a next goal location. These models primarily focus on simulating specific neuron types, largely omitting task-driven cognitive demands and internal goals[18,19,23,24,27–29]. While a few models might appear to address goal selection[20–22,25,26], they ultimately rely on external intervention. Either a target object is explicitly provided to the model by human researchers[20,21,25,26], or a specific sequence of predetermined actions is fed to the agent[22]. In both scenarios, the agent does not genuinely choose the next place to visit; at best, it is only capable of forming a path to an externally designated location via mental navigation[20,21].

This fundamental limitation extends universally to SLAM systems as well. Because these frameworks[32–40] are explicitly engineered for mapping and localization, they lack the inherent cognitive capability to autonomously decide on a destination. Instead, the goal is typically provided by a human operator or a separate, higher-level planning module, and even in learning-based architectures, goals are predetermined by researchers during training. Thus, SLAM systems are neither the same as nor leaning towards the internal, goal-directed sensory-motor loop that drives autonomous exploration and map building in biological agents. See Figure 9.

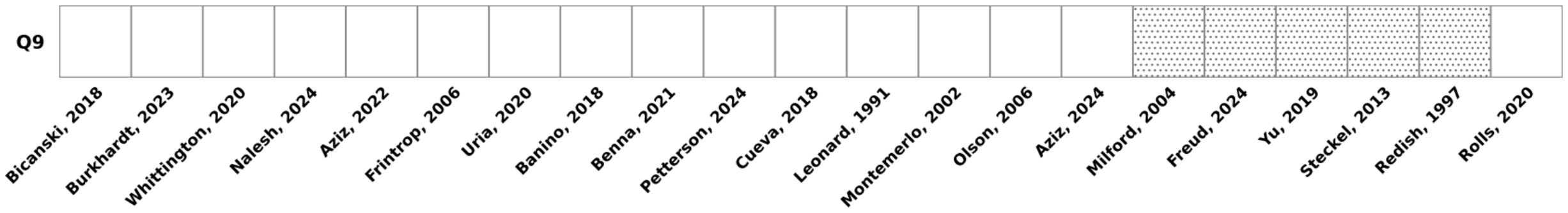

**Figure 9.** Model coverage for Q9.

## 11. Q10: From Where Could I Best Look at This?

To determine the best vantage point, biological agents rely on complex neural interactions to actively direct their focus. In rodents, the hippocampal replay of place cells, combined with goal trajectory information conveyed in prefrontal areas, enables the animal to choose how a target object or place is viewed. In primates, this process is even more specialized; gaze position and saccade direction cells, alongside interactions between the HC and PFC that convey goals and task demands[62,63], actively guide how to optimally look at the next thing or place.

This question emphasizes the critical role of active viewpoint selection in spatial cognition. Perception is inherently tied to a viewing position, and not all viewpoints are equivalent for gathering necessary information or satisfying a specific visual goal. An ideal spatial representation must therefore support the search for optimal viewing locations by providing data on both visibility and reachability. However, as noted previously, current afferent-computable architectures omit the active mechanisms required to direct gaze or determine this best viewpoint[18,19,22–29]. Even the few models that do incorporate visual attention tend to rely on overly simplistic mechanisms that lack the intricacies needed for true viewpoint optimization[20,21].

Similarly, the surveyed SLAM systems universally fail to address this capability, operating strictly under a passive perception paradigm. Approaches ranging from classical and graph-based mathematical mapping[32–34] to biologically-inspired neural-mimetic architectures[37–40] merely process the sensor, sonar, or neural data they passively receive without actively controlling sensors for superior perspectives. Even modern visual frameworks fall short of active viewpoint planning: learning-based SLAM[35] extracts semantic labels from passive visual streams, while attentional SLAM[36] applies visual saliency simply to filter landmarks from incoming camera frames. None of these systems are the same as, or leaning towards, the active viewpoint selection required in biological vision to purposefully move closer to objects, refine binocular depth estimates, and establish overlapping correspondences across successive views. See Figure 10.

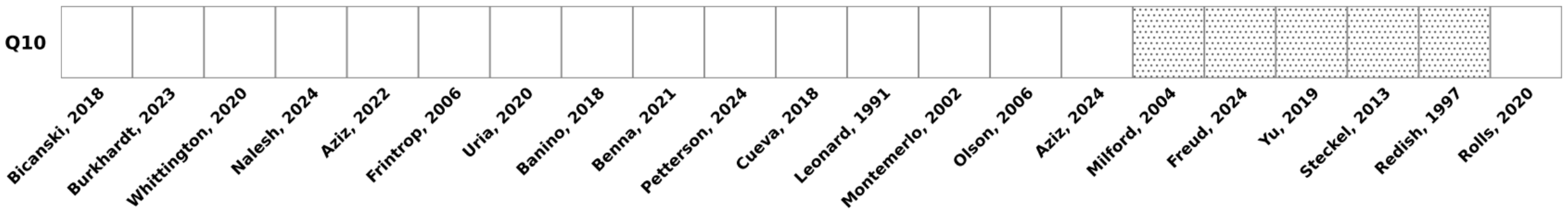

**Figure 10.** Model coverage for Q10.

## 12. Q11: How Do I Go There?

To answer the question of “How do I go there?”, an agent must be able to plan a path by actively relating its past, present, and future positions. Path integration equips rodents with this exact ability, allowing them to connect discrete locations via goal trajectories relayed through prefrontal areas and the sequential replay of HC place cells (See section 10 for details). As highlighted in section 4, vestibular and proprioception in connection with vision are main facilitators to path integration. In primates, similar mechanisms are utilized to relate multiple positions in the environment, though visual representations play a much more prominent and advanced role in their spatial mapping system[13,64]. The discovery of gaze position[65] and saccade direction cells[66], which are distinct from similar representations in standard visual and oculomotor areas[65], highlights this deep integration of vision in primate navigation. Interestingly, Killian et al.[66] found that saccade neurons in the primate EC signal both past and future saccade directions, hinting at an internal trajectory mechanism that relates past, current, and future spatial views to guide movement.

In the case of afferent-computable models, although some incorporate basic path integration, the capacity to actively relate various locations to infer a path is absent in most[18,19,23–29]. Notable exceptions are the works of [20,21], where current and target locations are related through mental navigation and top-down imagery. In these systems, given a current position and a future location expressed via top-down signals, the model utilizes a simple algorithm to compute a trajectory between the two. While the Tolman-Eichenbaum Machine (TEM) proposed by Whittington et al.[22] may appear to address this by using a learned graph to represent environmental structure, it ultimately falls short. In TEM's graph, nodes and edges represent places and their relations, respectively; however, the model receives these relations strictly as inputs to predict a final position, rather than actively inferring the spatial connections to plan a route.

To overcome this limitation and actively infer the spatial connections between distinct states, models must treat these relationships as explicit constraints rather than mere inputs, which is precisely how several robotic navigation frameworks operate. Graph-based SLAM[34] explicitly represents the relationship between past, present, and planned locations by structuring the environment as a traversable graph of pose nodes connected by spatial constraint edges. Similarly, biologically-inspired SLAM frameworks construct semi-metrical topological maps to connect locations: the “Experience Map” in RatSLAM[37] represents the environment as a graph of connected experiences preserving local metric details like distances and angles to enable path planning, a strategy shared by BrainSLAM[40], NeuroSLAM[38], and BatSLAM[39]. By contrast, classical filter-based methods[32,33] and modern visual front-ends[35,36] focus on state estimation, semantic mapping, or landmark selection rather than maintaining an explicit traversable connectivity graph, leaving route computation to external path-planning modules. These action-connected pose graphs and experience maps can be interpreted as similar to the biological linking of local views by the actions that connect them. However, they are not exactly the same, as SLAM relies on global graph relaxation to maintain metric consistency rather than purely relative, egocentric re-mapping. See Figure 11.

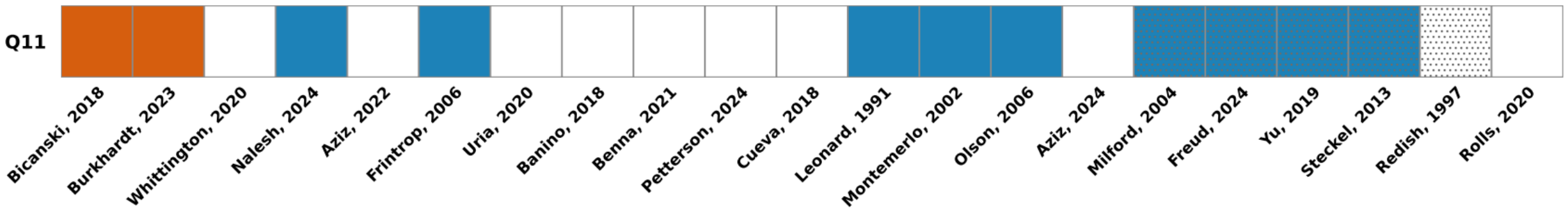

**Figure 11.** Model coverage for Q11.

## 13. Q12: What Should I Remember?

Addressing the expansive question of “What should I remember?”, biological systems demonstrate a remarkable capacity to organize relational knowledge well beyond spatial coordinates. Eichenbaum's[67] view on the organization of these broader relations in rodent and primate cognitive mapping systems has been strongly reiterated by subsequent research[68–70]. These studies place an emphasis on organizing knowledge to support flexible behavior across both spatial and non-spatial domains. The hippocampus (HC) plays a critical role in forming these relations and organizing memory for spatial mapping and navigation. It enables the rapid incorporation of new information into an existing map[71], the formation of long-term memories[67], and the continuous updating of the map based on current cognitive demands and goals[72].

In contrast to this dynamic biological memory, the general theme among afferent-computable models revolves around strictly fixed representations of places or objects once those initial encodings are established[18,19,23–29]. There are a few notable exceptions, however, such as the Tolman-Eichenbaum Machine (TEM)[22] and the models proposed by Bicanski & Burgess[20] and Burkhardt et al.[21]. In TEM, while object representations remain fixed, the HC place neurons provide a conjunctive memory representation of grid cells and sensory input. These neurons are modeled in an attractor network whose weights are learned via a Hebbian rule, allowing them to change with experience over time. Similarly, Bicanski & Burgess[20] and Burkhardt et al.[21] employ Hebbian learning in specific parts of their model (primarily egocentric representations) to allow experience-based plasticity and determine what to commit to memory. Yet, even with Hebbian learning modifying parts of these networks[20–22], none of these models incorporate the concept of salience to determine *what* specific sensory input is actually worth committing to memory, a feature crucial for flexible behavior and knowledge organization.

This limitation is largely mirrored in SLAM systems. In traditional SLAM[32–34], what is “remembered” is strictly the geometry of the environment and the robot's physical path through it, with all spatial information generally retained and uniformly optimized. Biologically-inspired approaches[37–40] similarly commit every novel visual, acoustic, or neural experience to their topological maps using fixed similarity thresholds, without evaluating behavioral relevance or selectively discarding low-value memories. In more advanced learning-based SLAM[35], the system learns to identify and remember stable features useful for localization, while attentional SLAM[36] selectively retains visually salient landmarks. Although this feature selection in learning-based and attentional SLAM can be interpreted as leaning towards selective retention, it is not exactly the same as the hierarchical abstraction, selective information loss, and representational compaction required by biological memory, because SLAM lacks cognitive evaluation of semantic importance and prioritizes geometric completeness over strict biological storage limits. See Figure 12.

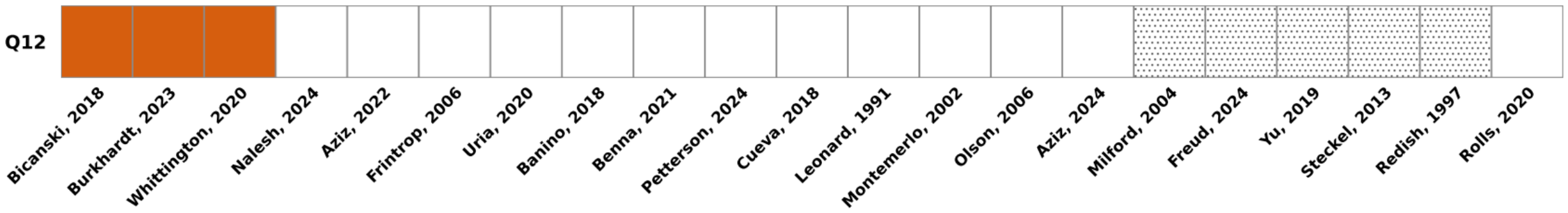

**Figure 12.** Model coverage for Q12.

## 14. Q13: How Do I Make Sure I Can Get Back Here?

To ensure path tracing and goal-directed navigation back to a home base, both rodents and primates actively modify their local environment, a process that forces dynamic recalibration of their internal spatial maps. In rodents, physical alterations such as scent-mark deposition establish local chemical landmarks that trigger olfactory scene recognition along a returning path[73]. Conversely, given the visual dominance in primates[5,74], intentional modifications to the environment act as behaviorally important, visually salient features that dynamically re-weight egocentric priority maps within frontoparietal networks[75]. By directing foveal gaze toward these prioritized landmarks, the frontoparietal priority map provides the focused visual input necessary for the scene-selective cortex (PPA and RSC) to extract an updated spatial layout and visual geometry[76]. This visual layout information re-tunes the receptive fields of hippocampal spatial view cells[29], allowing the primate to recognize its location within the broader allocentric map and systematically retrace its route back to the home base.

Translating this active environmental engagement into artificial architectures reveals a significant capability gap. Current afferent-computable models frame spatial mapping strictly through path integration, relying on pre-processed self-motion signals[29], implicit representations[18–22,25–27] or explicit architectural mechanisms[23,24,28]. However, because these models operate solely on passive self-motion in static spaces, they cannot address the fundamental challenge of return navigation: “How do I make sure I can get back here?” Answering this question biologically requires proactive spatial preparation during the outward journey. As demonstrated in rodents and primates, ensuring a reliable return path demands an active loop where environmental modifications generate high-salience cues that feed into frontoparietal priority maps, trigger visual scene extraction, and drive hippocampal map recalibration. Because current afferent-computable models lack the agency to transform their surroundings, their spatial maps remain static abstractions, incapable of leveraging active environmental modifications for reliable wayfinding and goal-directed return to a home base.

While biological agents might physically alter the environment to assist navigation, i.e. leaving a trail of breadcrumbs, robotic systems rely entirely on the integrity of their internal mapping mechanics to solve this problem. Unlike physical manipulation or active sensing, ensuring returnability is a foundational strength of SLAM. Classical and graph-based models[32–34] achieve returnability by continuously maintaining global stochastic maps or traversable topological pose graphs that explicitly link historical movement with current locations. Biologically-inspired approaches[37–40] encode these pathways by consolidating visual templates, neural data, or acoustic sonar signatures into linked nodes within Experience Maps or hybrid metric-topological maps. Modern visual frameworks similarly support return navigation, either by generating a continuous neural representation of the semantic layout[35] or by supplying high-quality salient landmarks to stabilize an underlying metric map[36]. While SLAM's continuous map maintenance and loop closure can be interpreted as leaning towards the same functional outcome of reliable returnability, the underlying mechanism is not exactly the same as active environmental modification or the compacted, egocentrically chained memories used by biological agents. See Figure 13.

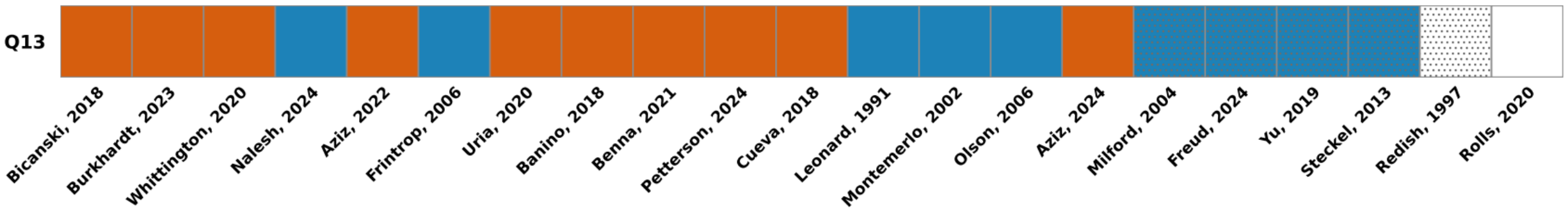

**Figure 13.** Model coverage for Q13.

## 15. Q14: What Does ‘Here' Mean and Where is ‘There'?

This question refers to the fundamental necessity of an overarching spatial frame of reference. In the absence of an external positioning system (such as GPS), “here” must be established internally by the agent as an egocentric frame, while “there” relates to locations within the broader environment forming an allocentric frame. To function effectively, an agent must be able to continuously transform and relate spatial information between these two coordinate systems.

Biologically, egocentric reference frames represent spatial features via distance and bearing relative to the agent. In rodents, these egocentric representations are relative to their head orientation[77,78]. In primates, the picture is considerably more complex; early visual spatial direction is initially coded in retinal position, which is subsequently transformed across frontoparietal and medial temporal circuits using gain fields to construct body-centered frames[74,79]. Convergent binocular vision in primates provides depth estimation necessary to encode the egocentric distance of objects , which also relies on knowledge of the geometry of head pose relative to the environment[80–84]. Building upon this scaffolding, the retrosplenial cortex (RSC) acts as the central computational hub that transforms these first-person egocentric perceptions into world-centered (allocentric) representations. By combining egocentric spatial vectors with allocentric directional signals, the RSC allows a navigating agent to distinguish “here” (local, viewpoint-dependent sensory space) from “there” (global, viewpoint-invariant map locations)[85–88].

Translating these frames of reference to artificial architectures reveals significant ambiguities. Notably, none of the models incorporates convergent binocular vision for depth estimation[18–29]. Additionally, although place cell activations in all surveyed afferent-computable frameworks allow the model to broadly distinguish “here” (the location of strongest activation) from “there” (any other weakly activated spatial location), explicit egocentric representations are not universally present[18,22–24,27]. Even among models that do include egocentric features[19,25,26,28], the transformation from internal egocentric representations to allocentric place cells is often ambiguous. Specifically, because these representations are implicitly learned, it is unclear whether an explicit transformation actually occurs within their architectures. Only a few models[20,21,29] formulate explicit transformation mechanisms. Nevertheless, across all models, achieving diverse spatial representations still critically depends on an external oracle frame passed as an input. Consequently, even models equipped with explicit transformation mechanisms fail to construct the notions of “here” and “there” in a truly self-contained manner.

In contrast, SLAM systems are explicitly engineered to define these parameters, utilizing mathematically rigorous or network-driven transformation mechanisms to bridge the gap between “here” and “there.” Classical and graph-based models[32–34] explicitly define “here” as the agent's sensor or pose center and “there” as absolute coordinates on a global map, bridging the two via Extended Kalman Filters, particle distributions, or global graph optimization. Biologically-inspired approaches[37–40] rely on continuous attractor network dynamics to translate the egocentric agent state into the allocentric nodes of an Experience Map or hybrid topological map. Modern visual frameworks likewise manage these relationships, either implicitly transforming egocentric perspectives into an allocentric semantic map through deep network weights[35] or delegating coordinate transformations to an underlying standard SLAM architecture[36]. While the topological Experience Maps of biologically inspired SLAM can be interpreted as leaning towards a more relative, experience-anchored representation, none of the surveyed SLAM frameworks are exactly the same as biological spatial reference systems: SLAM constructs an explicit allocentric map as a matter of mathematical convenience, whereas biological agents operate without an external coordinate origin and must ground spatial relationships in egocentric experience. See Figure 14.

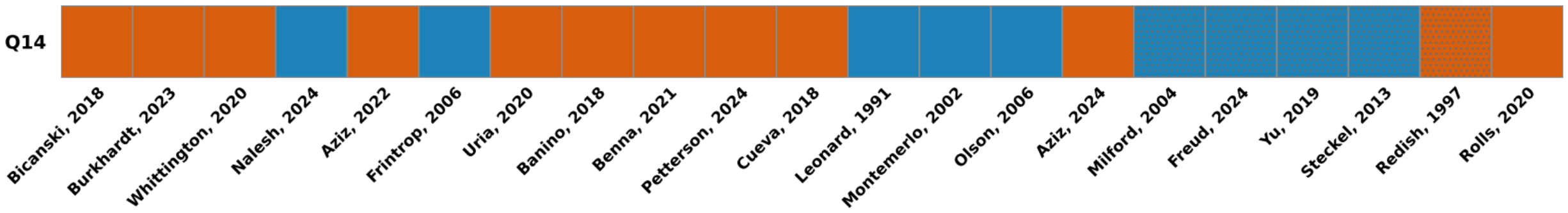

**Figure 14.** Model coverage for Q14.

## 16. Q15: How Do I Manage What I Know?

In both rodents and primates, pattern separation and completion are essential for managing what they know[89,90]. Specifically, pattern completion enables generalization, whereas pattern separation allows the brain to distinguish between familiar and novel environments. In unfamiliar settings, spatial representations are less robust, and exploration improves these representations by shifting the hippocampus into a learning state[91]. During this phase, inhibitory cells are suppressed, facilitating the formation of new place fields[92]. While rodents typically explore through physical locomotion, primates rely heavily on visual exploration[5,49,60]. Despite these differing modalities, environmental boundaries play a critical role for both species, anchoring the spatial map and driving the creation of new place fields whether discovered through movement or visual exploration[93,94].

To effectively answer the question of “How do I manage what I know?”, an agent must possess mechanisms for maintaining, updating, abstracting, and selectively forgetting elements within a spatial map to ensure it remains manageable and consistent over time.

At first glance, the presence of place cell representations across all surveyed afferent-computable architectures suggests that they successfully construct and manage such a spatial map. A closer examination, however, reveals that these frameworks rely heavily on an external oracle frame provided as input, such as metric values of translation and motion direction, or even explicit spatial coordinates used in a supervised learning setup. Consequently, these models *do not truly build a spatial map*. Instead, they merely *learn spatial representations within a pre-existing allocentric frame*. Furthermore, once learned, these representations remain entirely static in most models[18,19,23–26]. A few approaches, however, employ Hebbian (or Hebbian-like) learning rules to continuously update network weights through experience[20–22,27,29]. This plastic approach allows the network to abstract new spatial features while actively fading out infrequently encountered ones. Among the reviewed models, Redish & Touretzky[28] proposed a conceptual framework that includes a goal subsystem for trajectory planning.

While biological cognition actively abstracts and forgets information to manage its cognitive resources, robotic SLAM systems manage knowledge primarily through continuous data integration and algorithmic optimization. Classical and graph-based approaches[32–34] manage their internal maps through mathematical updates upon loop closure, such as applying EKF updates, adjusting particle weights, or running global graph optimizations, thereby adopting a resource-heavy “store-everything-and-optimize” strategy rather than selectively discarding data. Biologically-inspired models[37–40] manage spatial knowledge via continuous attractor network dynamics, triggering realignments of their underlying topological or hybrid maps when familiar templates or neural signals are encountered. More recent visual frameworks manage knowledge either by continuously updating neural network weights as stable semantic features are tracked[35] or, in the case of attentional SLAM[36], by filtering out irrelevant perceptual clutter directly at the visual input layer before it reaches the mapping engine. While this sensory-gateway filtration in attentional SLAM and the continuous realignment in biologically inspired SLAM can be interpreted as leaning towards resource-aware map maintenance, none of these methods are exactly the same as biological memory management, which must hierarchically abstract, compact, and stitch continuous sensory streams into long-term memory without storing globally optimized raw data. See Figure 15.

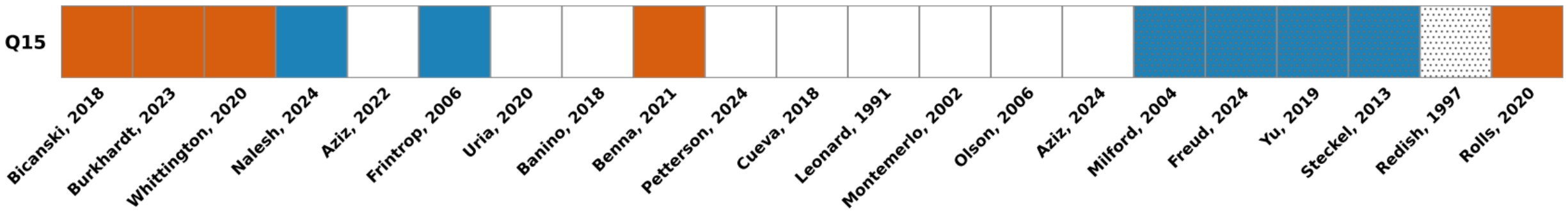

**Figure 15.** Model coverage for Q15.

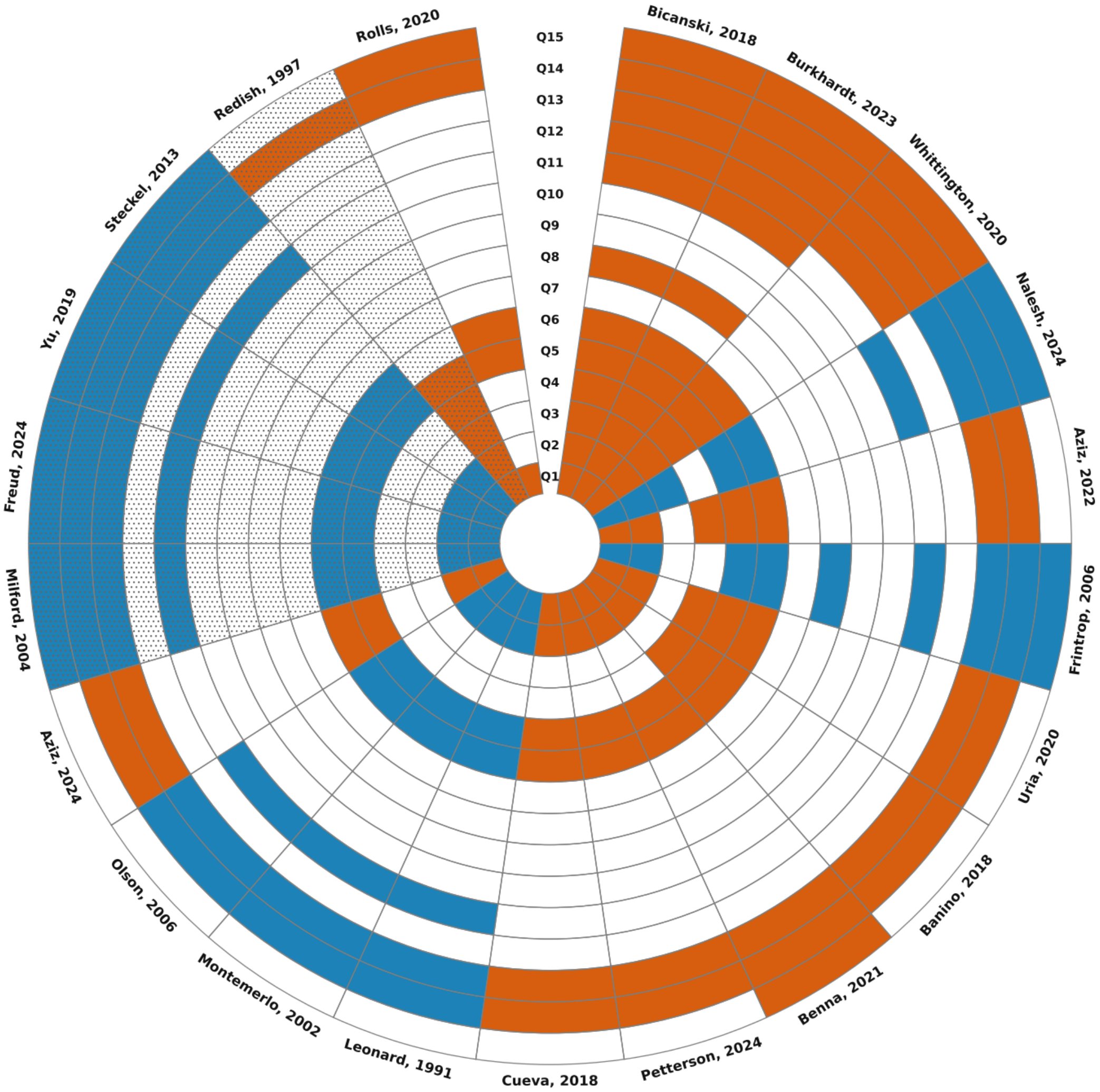

**Figure 16.** Spatial mapping architectures. The polar plot represents capability of the reviewed architectures across the 15 spatial mapping questions. The plot unifies the single question figures for these questions presented earlier. Each reviewed paper is represented by a cell in this polar diagram. If the square is colorless, this means that the paper does not generally support the answering of a particular question. If the square is colored, it means the paper does support the question, and its color codes the type of model the paper describes. The afferent-computable and SLAM papers have orange and blue cell fillings, respectively. The models with gray dots in their respective cells represent those without reliance on an external coordinate system; solid colors mean the model is developed by assuming an externally provided coordinate system. The reviewed models are ordered, clockwise and descending, based on the number of supported questions.

## 17. Evaluating Sensory Grounding and Embodiment

Figure 16 provides a unifying overview of the individual figures presented while discussing how each of the reviewed architectures addresses the sailor's 15 questions. Each of the single question plots of the previous 15 sections now appears within this plot to enable a global perspective of competencies among models. Each of the blank regions highlights topics that point to future directions of research.

Shifting focus to sensory integration, biological spatial mapping literature demonstrates the integration and interconnection of three primary senses: vision, vestibular, and proprioception (detailed further in Section 18). To assess how closely artificial systems mirror this biological foundation, we evaluated each reviewed architecture along two dimensions: the level of sensory preprocessing applied to its inputs and whether the system is physically embodied (classifying simulation-only agents as non-embodied). We categorized sensory inputs into three processing tiers:

- **Pre-processed:** Sensory signals are abstracted to their highest level prior to entering the model (e.g., one-hot object encodings or ground-truth velocity vectors).
- **Partially processed:** Sensory inputs are provided as intermediate embeddings or compressed templates that still require further transformation within the architecture.
- **Afferent-computable:** Raw sensory streams serve directly as input and are processed internally by the mapping architecture itself.

Figure 17 summarizes this evaluation, revealing four distinct patterns across the literature. Specifically, although most models utilize more than one sensory modality, often only one input is received in raw fromat, while the secondary modalities are either pre-processed or omitted altogether. We refer to this pattern as X-dominant, where X denotes the raw modality (vision, vestibular or proprioception). For example, in vision-dominant architectures process raw visual signals internally while receiving vestibular or proprioceptive inputs in pre- or partially processed forms. Exceptions to this pattern are a few architectures with balanced sensory input across all three senses. Surprisingly, however, these balanced architectures only receive pre-processed inputs. While they demonstrate the potential to integrate all three sensory inputes without neglecting one or two, they remain only first steps toward the ultimate goal of building a spatial map directly from raw sensory streams. Finally, **embodiment** is concentrated almost exclusively within the proprioception-dominant cluster, which consists entirely of SLAM frameworks. Unlike purely theoretical or simulation-based models, physically embodied SLAM agents depend heavily on raw proprioceptive odometry (and, in visual SLAM, raw camera feeds) to anchor their maps in real-world motion, underscoring the tight coupling between physical embodiment and afferent sensory processing.

Figure 18 depicts this evaluation by plotting each architecture on a color wheel, treating the three sensory processing tiers as (R, G, B) values to assing each model a color. Placement is then determined continuously by these mapped RGB values: hue reflects the balance among vision, vestibular, and proprioception, whereas radial distance reflects mean RGB intensity. Equal triple contributions $(k, k, k)$ with $k = 1, 2, 3$ appear in the center gray hub, with the shades of gray determined by $k$. This region corresponds to the balanced group in Figure 17; because those architectures only receive pre-processed sensory input, they all overlap onto a single light-gray circle. Finally, hatched circles indicated embodied methods. The rings and wedges in Figure 18 serve as visual guides for simpler color wheel visualization. In this depiction of models, the ideal architecture would be dark gray, a benchmark none of the reviewed architectures meet. Similarly, within the colored rings, an ideal architecture would sit in a mixed sensory segment at a larger radius, *i.e.*, outermost ring. However, with the exception of Frintrop[36] and Milford[37], the majority of the models fall within the two innermost rings, highlighting the widespread imbalance in the processing level of sensory input across all architectures.

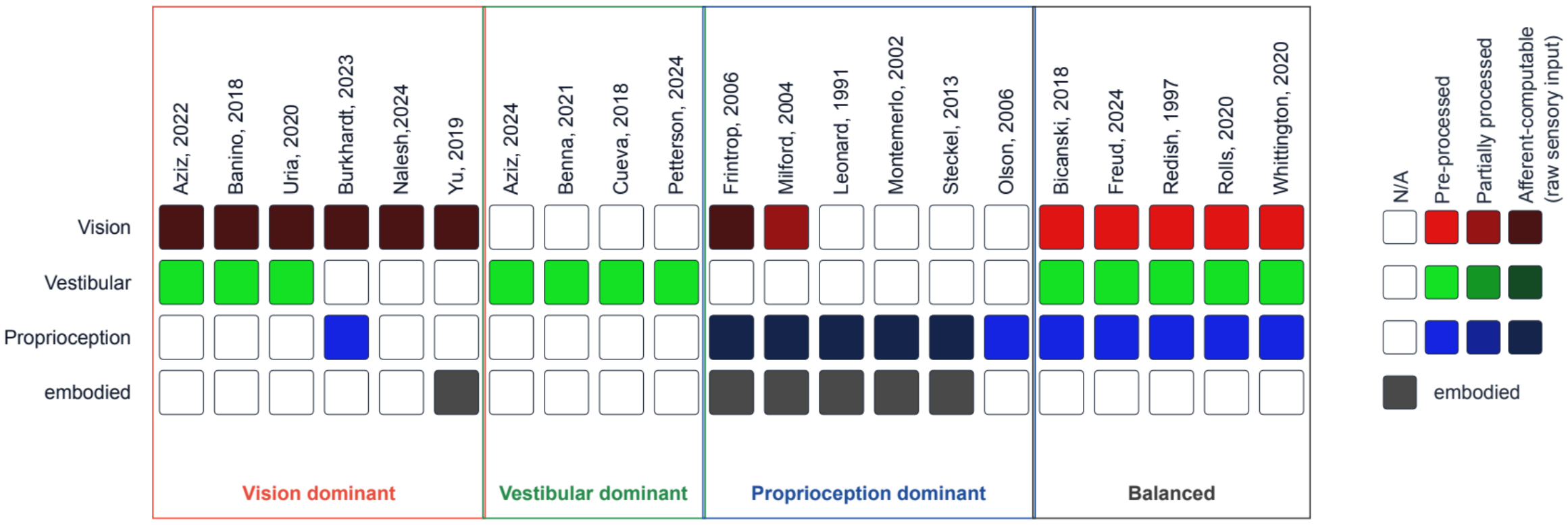

**Figure 17.** Sensory input processing levels and embodiment across the 21 reviewed spatial mapping architectures. Models are grouped into four profiles (Vision dominant, Vestibular dominant, Proprioception dominant, and Balanced) based on how vision, vestibular, and proprioceptive inputs are ingested (N/A, Pre-processed, partially processed, or Afferent-computable) and whether the system is physically embodied.

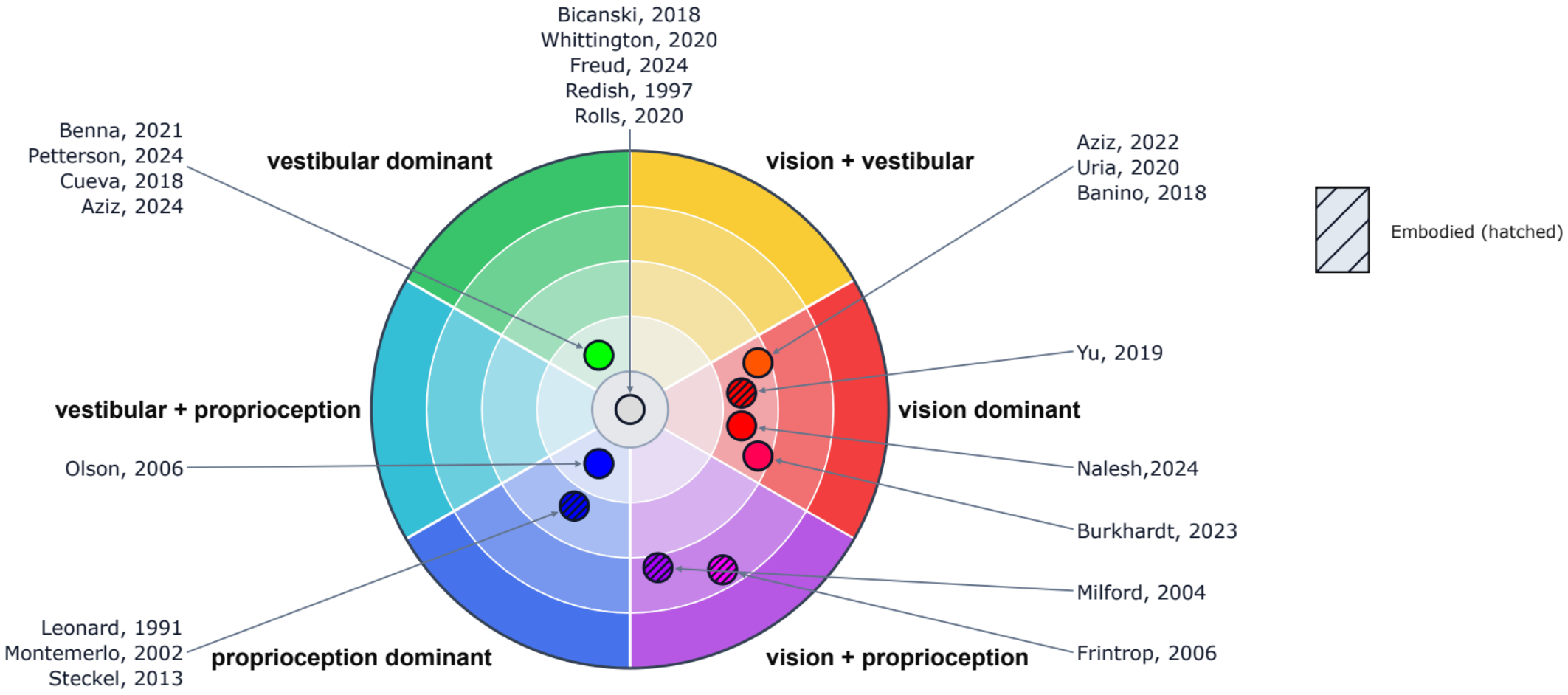

**Figure 18.** Distribution of reviewed architectures within the RGB sensory gamut wheel (red: vision; green: vestibular; blue: proprioception). In this visualization, the three sensory processing tiers are treated as (R, G, B) values, assigning each model a color. Placement is then determined continuously by these mapped RGB values: hue reflects the balance among vision, vestibular, and proprioception, whereas radial distance reflects mean RGB intensity. Equal triple contributions $(k, k, k)$ with $k = 1, 2, 3$ corresponding to balanced group in Figure 17 appear in the center gray hub, with the shades of gray determined by $k$. Hatched regions denote physically embodied systems, all of which fall within the SLAM literature. The rings and wedges of the color wheel are simplified for visual clarity. In this visualization, an ideal model would fall in the center region with a dark gray fill. In the colored segments, an ideal model would fall in the mixed sensory regions and on the outermost rings. This figure clearly shows that the reviewed papers mostly reside in single dominant sensory regions and within the inner rings of the color wheel.

## 18. On Building a Map

Earlier, we pointed out that among the underexplored questions was the issue of how the egocentric and allocentric maps are constructed, connected and maintained. We learned during our review that most research focuses on their use, that is, navigation, rather than map building.

There is now almost universal agreement that hippocampal (HC) function plays an important role in spatial coding, but the details are widely debated. In our survey, the Redish & Touretzky paper[28] provides a detailed model of how this might occur in rodents and RatSLAM[37] provides an effective rodent-based algorithm for a robotic realization. We note that representations in rodents differ from those in humans[4].

As a reminder, definitions are repeated. Allocentric maps (world-centered) represent positions of objects, landmarks, and places and their interrelationships encoded in relation to a framework external to the agent and have a metric Euclidean structure. An egocentric map encodes self-to-object distances and directions in which the agent might view or move, or bearings, represented independently of the global layout of the environment. The origin is internal to the agent and might be a center of mass of the body, or of the head, or even of the eyes. Our review and ensuing analysis led us to question aspects of these definitions.

What is a map? A map is an abstract representation of the physical features of a portion of a physical environment graphically displayed on a planar surface (e.g., sheet of paper). Maps display signs, symbols, and spatial relationships among the features. They typically emphasize some features, generalize others, and omit certain features from the display to meet design objectives. There is a grid or set of coordinates by which specific points can be demarcated and there is a scale to allow measurements between map features. This guides the spatial mapping goal in this paper.

What is involved in building a map? For our current purposes, rather than proceed in a bottom-up manner, that is, move from existing neural data and observations towards a model, or considering an applied task and working towards its engineering solution, we will take a different path. We will consider what the functional components of map building may be and work top-down towards the observations. The goal is to point to a different direction for future human-relevant research on this topic, rather than to present a well-formed solution. Each will be discussed in turn.

## 18.1 A Map is Developed by Sampling a Continuous Sensory Flow

Our unlucky sailor had no external tools to help him with the questions that arose on his awakening. The only tools he had available were his senses (as is true for any animal that develops some sense of spatial environment): Vision, Audition, Olfaction, Gustation, Tactile, Vestibular, and Proprioception. He had no external framework with encoded landmarks and no external metrics. How are these senses used to answer his questions?

We can say that some of the human senses are useful for distant objects, others only when one moves, and some not so useful for mapping. For a spatial map, taste and olfaction seem of minor use in human perception. Audition might help coarsely localize sound but one can develop a spatial map without it. Tactile senses can provide detailed characteristics of an object but seem not central to mapping. We may assert that of the remaining, vision is primary and vestibular and proprioception senses support vision.

When our sailor awakened, he looked out and immediately could create a 3D visual representation of what he saw. This representation is due entirely to binocular vision whose computation is intimately connected to the geometry of his eyes, head and body with respect to the environment and what is seen. Supporting roles are played by the vestibular and proprioceptive systems that signal pose, position, orientation and movement, the sailor's head and body geometry and how it changes with movement in the world; these quantities are used in computing both monocular and binocular qualities of the scene.

We note that any explanation regarding the use of these senses is tightly constrained: whatever is being sensed or computed seems effortless and feels immediate. There seems little or no conscious deliberation involved during sensing, although our sailor did think about the goals for each when thinking those questions.

Each time our sailor uses his sense of vision it is by fixating his eyes on some point in the world (see[95] for broad overview of eye movements and their characteristics). Fixation duration (pause between movements) lasts roughly 200 to 300ms, during which the eye gathers visual information. Saccade duration (the movement from one fixation point to the next) lasts 20 to 200ms. Each saccade needs to be prepared, that is, it has an initiation latency of about 175 to 200ms. Thus, what feels effortless really involves several specific and time-consuming components. What the sailor sees during a fixation can also be characterized, and for mapping purposes, this is rather specific. Overall, from the line of gaze, the (monocular or binocular) visual field extends about 220° horizontally and 50° upwards (superior) and 70° downwards (inferior) vertically. Binocular overlap covers the central 120° (diameter) of this field. The parafovea covers the central 5° of this where one might expect the best color representation and finest spatial resolution would occur. The higher layers of the primate visual cortex represent what is seen with high fidelity only in the central 30° or so of the visual field[96]. Finally, each retina includes a blind spot, in humans located about 12–15° temporally and 1.5° below the horizontal and is roughly 7.5° high and 5.5° wide.

In this field of view, the primary means of measuring distances is our sailor's convergent binocular vision. Human binocular vision has well-known limitations. Estimation of physical depth by binocular vision is very accurate in the near field (less than 1.5m). Accuracy declines in the intermediate field up to 20m but is good especially for objects on the ground plane or with locomotion. In the far field (greater than 20m), estimates mostly undershoot, they are significantly shorter than reality. Further, depth estimation is very dependent on knowledge of the geometry of head pose with respect to the environment[80–84].

These are constraints on the extent and fidelity of visual perception that impact mapping. It cannot be assumed that a single fixation on a scene provides all information about the scene with homogenous fidelity. Humans and animals compensate for these characteristics by fixating frequently in order to sample portions of interest with good fidelity which then implies that correspondence processes that link fixations are necessary and integral.

What could ‘whatever is being sensed or computed seems effortless and feels immediate' mean? This means that less than 250ms of processing/computation is required for each instance. Thorpe[97] showed how primates require about 250ms to respond, via finger motion, to a visual stimulus. He showed that this is roughly the time it takes for a visual stimulus to travel from the eye, through the visual cortex, to frontal cortex, to the motor system and then to the finger; one big loop through the brain. This is also similar to the time between successive eye movements in humans. Thorpe's past research[98] showed that simple object classification can be decided (not acted on) in roughly 150ms. Tsotsos[99] used the term ‘immediate vision' to characterize the same scope of his complexity analysis of a single feedforward pass through the visual system. Roughly the same time period covers what DiCarlo et al.[100] describe as core invariant object recognition, the ability to identify objects in visual images in the central visual field during a single, natural viewing fixation. Marr's reconstructionist theory of visual perception[101] was claimed to represent visual human processes during the first 160ms after stimulus presentation. Any theory of spatial mapping needs to be subject to such timing constraints. A final important data point here is that the effects of visual attention appear after this first feedforward pass of the visual system and do not impact perception until perhaps a further 200ms or more[102,103].

The same kind of temporal constraint must be true for the vestibular and proprioceptive senses, but similar details on their performance seem less well documented. In the same way that Thorpe showed the full flow of information from retina to finger press, a theory of spatial mapping should account for how the continuous flow of sensory information moves through the mapping mechanism from what is being perceived through to its eventual home in memory, subject to the timing and processing constraints just described.

## 18.2 Frame of Reference

As the sailor moves to arise from the beach on his awakening and becomes upright, his visual fixations continuously change, and new configurations of images and geometries are involved. Somehow each change in this sequence is linked to the previous and the correspondences between them are recorded. Everything is encoded with reference to our sailor; all images and anything computed about them are with respect to the sailor's internal coordinate origin. There seems no alternative. Every time he moves this record of perceptions, visual geometry and correspondence is noted. And very quickly, a usable map-like representation can be created. This simple plan has many issues to be resolved, not least of which is that the unending visual stream cannot possibly be stored like a video; it's just too much. There must be some form of compact abstraction that is retained but which is directly usable in other computations. This could only work if there is a common frame of reference. Correspondence of this kind is not an easy problem to solve, but computer vision has found very good solutions (e.g., the SLAM algorithms mentioned in the review routinely perform such computations) which tells us it is not impossible.

This points to a possible skeleton for the egocentric representation. Consider the allocentric map. Again, the only tools for our sailor are his senses. He stands up and his viewpoint changes, i.e., the eyes now view the world from different positions. He begins to move and each of his eyes, head and body move through the environment. With every motion, the same process occurs as before. However, an allocentric representation is thought to encode the world in an external system: what could this be in this scenario? There is no external framework for our sailor. Everything regarding spatial mapping is in his head. He is able of course to connect objects in his world. Object inter-relationships can be inferred from successive fixations and correspondence among objects seen. This means that this aspect of the allocentric representation occurs after the egocentric is formed. Would this be metric and Euclidean?

Certainly, our sailor can with a few fixations develop an internal map of his beach with metric depth for near objects and qualitative depths for the more distant. It is clear that he needs to move around, to come near to objects in order to develop good estimates of distance. His proprioceptive and vestibular systems contribute here through feedback of amount of travel and body and head pose and orientation. However, these are all relative to himself, not an external framework or origin. With minimal effort, he likely can include relative distance information among pairs or groups of objects as well, but again, these are with himself as origin. As he moves about, there may be some object that he can use as a landmark, his grounded boat, for example, or the structure he sees in the distance. Relationships of objects can be encoded to these landmarks as well, but in the end, these are all rooted to his own self-origin.

Any Euclidean nature to a spatial representation must also arise via his senses. A Euclidean space (we simplify here) is one where there are three orthonormal coordinate axes and any point in the space can be denoted by 3 coordinate values. Interestingly, the human vestibular system contains three semicircular canals that are approximately orthogonal to each other: horizontal, anterior and posterior. The horizontal is closest to the ground plane while both anterior and posterior canals are oriented at approximately 45° between frontal and sagittal planes (dividing the body vertically into front and back and left and right halves respectively). In other words, this seems to provide for a three-axis coordinate system that can be sensibly related to a pure Euclidean one and encode positions of objects in the world in internal coordinates, most likely rotational coordinates.

This means that an intimate connection among vision, vestibular and proprioceptive senses must be in play. There is no other way to connect what the visual cortex perceives to the spatial relationships among objects in the world. Specifically, they must be connected through the geometric correspondence among paths traversed by the body (3 degrees of freedom), head (6 degrees of freedom) and eyes (3 degrees of freedom each) and depth perceived through these paths via binocular stereo. In fact, each binocular fixation point can act as a transient allocentric coordinate origin (allocentric here is used in its etymological form, that is “other center”). The reason is that the physical path to that fixation has just been executed, it can be used to adjust the relative positions of what has been previously seen (re-map), and thus the observed world can be represented with respect to this origin. Thus, the allocentric origin changes fixation to fixation while all the relative positions among objects remain or are updated because their previous position was coded and the update vector of motion is known from proprioception.

There are many different coordinate systems in the literature for the human head and choice seems to depend on task. It is not as most texts and literatures suggest, an orderly 3-axis orthogonal system in the middle of the head or on the body; these are useful abstractions not realities[§]. Further, axes of rotation differ slightly with body motion and change during development. It is thus far from easy to choose an origin for the commonly used human head axes of rotation: pitch (motion roughly around the line connecting the ears, the interaural axis); roll (motion roughly around the line connecting the nose to the back of the head); and, yaw (motion roughly around the line connecting the top of the head down through the neck) (e.g.,[104,105]). In particular, roll is problematic because the head simply cannot roll around a fixed axis with zero translational motion. However, it seems that for the most part the pitch and yaw axes (with pitch limited if there is no neck motion) do intersect within a stable small region[104,106]. Suppose this is the egocenter, the origin of the human visual coordinate system, and a sketch is shown in Figure 19.

[§] Confirmed in consultation with York University oculomotor neuroscientist J.D. Crawford.

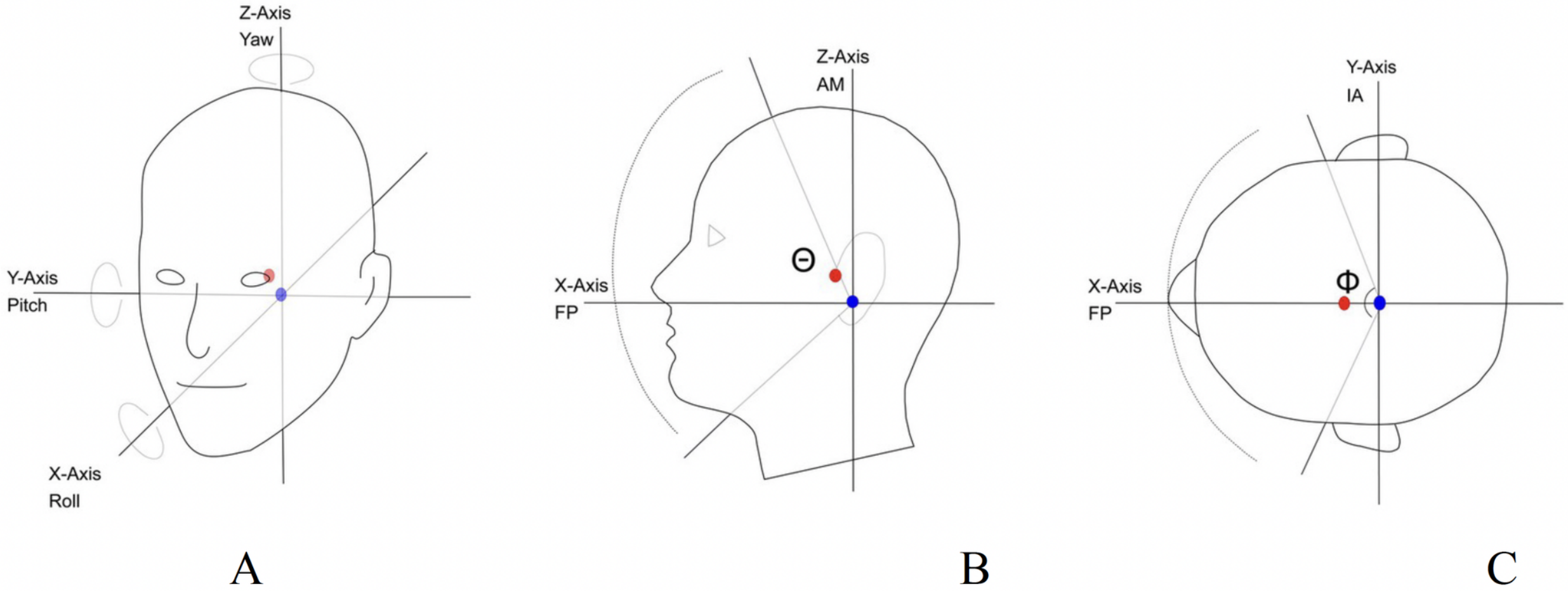

**Figure 19.** Human Head Frame of Reference. A. Commonly used head rotation axes across many disciplines. B. Range of head motion around the pitch axis is about 170°. The head center of mass is shown by the red dot while the intersection of pitch, roll and yaw axes are shown by the blue. The position of the blue dot represents the intersection of the interaural axis (IA), Frankfort plane (FP), and the auditory meatus (AM). Note that the two positions differ. C. Range of head motion around the yaw axis is about 160°. From a starting point of 0° along the roll axis of rotation, the maximal range of lateral bending to the left or right is approximately ±35° to 40° (Ferrario et al., 2002; Inokuchi et al., 2015). Lateral bending denotes the reality that the head bends at the neck and does not purely rotate, in this direction. (Panels A, B and C, plus specifications from[106] under Creative Commons Attribution License (CC BY)).

The two eyes, the vestibular and proprioceptive systems then would have a fixed physical geometry from this egocenter. Fixed is a relative term; head shape and geometry changes as a child grows to adulthood and as an adult grows older. Moore et al.[104] showed that the axes of rotation undergo small variations when the head is in motion. These realities emphasize that the overall system must be dynamically adaptive throughout life. It detects changes and adjusts itself to match, otherwise it would be unworkable. This is a major constraint on any proposed explanation or solution.

## 18.3 Representing What is Being Sensed

The local map to which we refer in the earlier section results from internal processes and seems necessarily egocentric. It is egocentric with respect to origin and coordinate axis system. This however does not mean the map is singular; the variation in accuracy and detail of perceptual abilities coupled with storage constraints requires something more.

Earlier, the accuracy of distance estimation was described and dependent on viewing distance: there is a near, intermediate and far field. Suppose that an observer's viewing position also might lead to a similar characteristic. From a single viewpoint, our sailor would see near, intermediate and far fields. This can form a map-like representation; let's call it the proximal map.

The input for the proximal map is the output of the vision system. That input encodes all of the features or objects in the current view, perhaps to varying degrees of accuracy, retinotopically, and was computed with knowledge obtained via the vestibular and proprioceptive systems as to eye binocular geometry (as in the algorithm for convergent binocular depth computation of Chi & Tsotsos[107]) and head position and pose. One of those features is surely depth for each item represented. The proximal map may extract the depth feature values from the retinotopic representation and create a three-dimensional representation with neurons now representing a cube of space $(x,y,z)$ — making depth explicit — rather than a slice of space $(x,y)$, in both cases relative to the observer's internal origin. Both have the time dimension to be sure. The proximal map is a set of neurons by which the three-dimensional nature of the world is explicitly represented, including the position of the observer since all depth features are with respect to the observer, through which the constant flow of sensory input of the observer passes.

The strategy for the creation of the proximal map follows hierarchical composition as originally conceived by Hubel & Wiesel[128]. From hypercolumns where all features are represented for each retinotopic position, they showed how new representations arise by hierarchically specializing and/or combining some features across spatial positions. The proximal map described here, as are the other representations, is a direct continuation of such a strategy for the visual hierarchy (Figure 20).

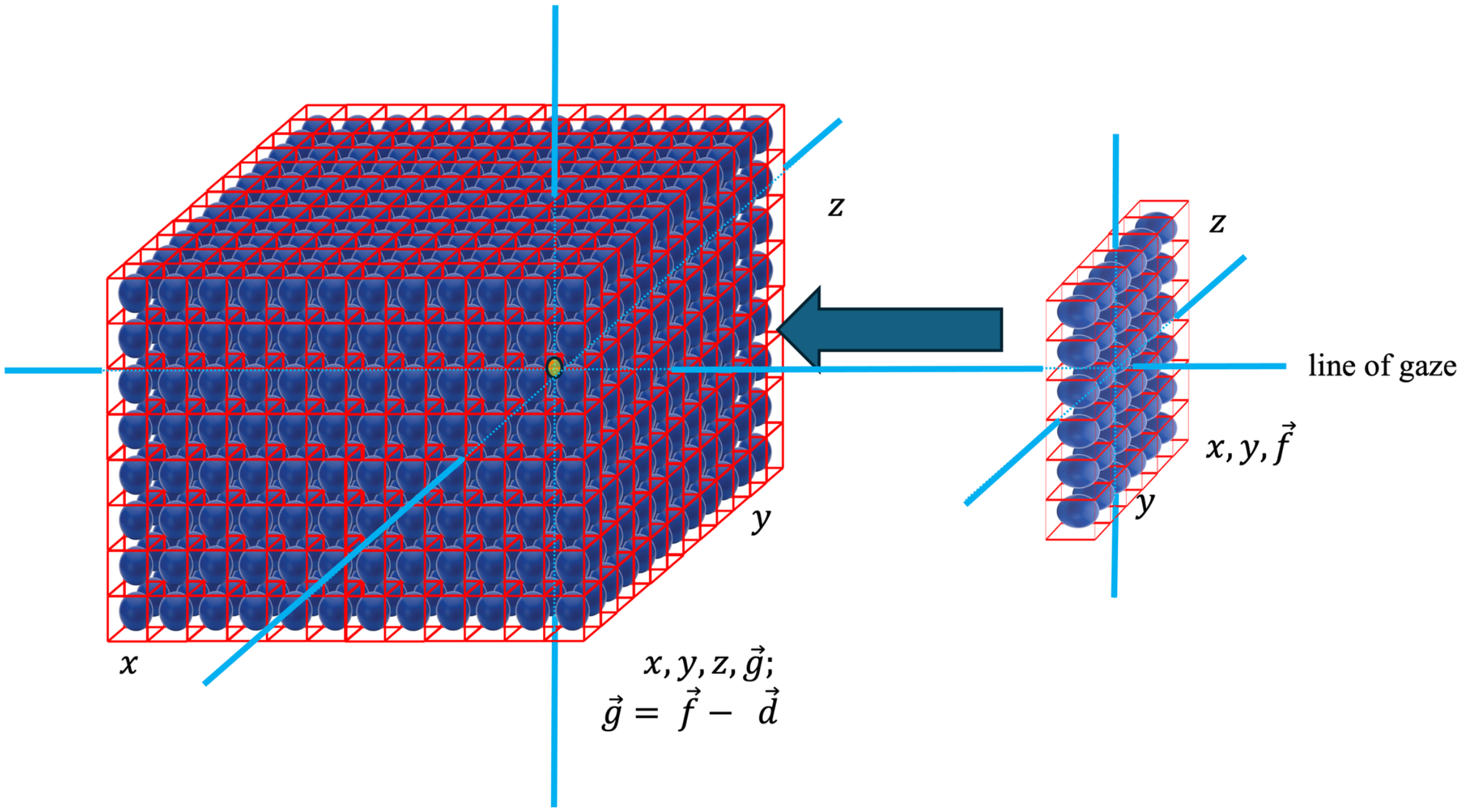

**Figure 20.** Proximal Map. The progression from retinotopic visual representation output from visual cortex to the unfolding of depth to create the proximal map. The ‘egocenter' is the small orange oval, at the intersection of the three spatial axes. Any features that are part of the vector $\vec{f}$ associated with depth, $\vec{d}$ (binocular distance, disparity, surface normals, etc.) that might assist with the creation of the $x$ dimension of this map are re-mapped and all of the remaining features, $\vec{g} = \vec{f} - \vec{d}$, remain encoded as they were for further use. The line of gaze is represented as a constant axis; it is always the center line of the representation. The egocenter is placed partly inside the proximal map to reflect two facts. Monocular vision has a total breadth of about 220°, thus there is some visual representation appearing to the side and behind the line that connects the two eyes. Second, in Figure 19, the Z and Y axes intersect behind the eyes marking the egocenter, and thus the retinal representation, spatially, is in front of this point.

## 18.4 Representing What Was Sensed

The proximal map is egocentric, local, and reflects what is currently being perceived. At the next fixation, there is a new proximal map. Successive fixations mostly have overlapping fields of view with previous views. Thus, it seems reasonable that in the overlap region, objects may be corresponded and be assigned different distance estimates from different viewpoints. Together with vestibular and proprioceptive knowledge of viewpoint movement, geometry can set a position for these objects in the map. We term this the transitional map, the link between what is currently seen to what was seen immediately prior; this map encodes correspondences during viewpoint transitions.

The transitional maps permit the next stage of processing in this flow, by enabling encodings of the actions between successive views, in other words, how did I get here? The actions are provided by the flow of information of the vestibular and proprioceptive systems as well as vision. More specifically, the visual encoding of an agent's egomotion provides the core of what is needed with confirming contributions from vestibular and proprioceptive systems.

Koenderink & van Doorn[108] and Longuet-Higgins & Prazdny[109] described affine visual motion and speculated on existence of the required velocity gradient channels in the brain. The affine model can be described by four quantities: image translation, image rotation, divergence, and shear. The first two terms specify respectively a rigid 2D translation and rotation of the fixated object. The third term describes an isotropic expansion (or contraction) that specifies a change in scale or a pure deformation. The shear term results in a distortion of the image pattern and corresponds to an expansion in a specified direction and a simultaneous contraction in the perpendicular one in such a way that the area of the pattern is preserved. Under perspective projection, the velocity vector at each point of an image is given by computing the derivative in time of the gray value changes at each pixel $(x,y)$ and yields $(u,v)$. This represents translational motion. Spatial derivatives are then taken of each velocity component $u$ and $v$ in the $x$ and $y$ directions ($u_x$, $u_y$, $v_x$, $v_y$). Combinations of these derivatives provide definitions of each of the remaining three affine motions: rotation, deformation, and divergence. These may be computed for each object in a scene providing their detailed motion characteristics. However, the same computations can be performed across a whole visual field yielding the details of an observer's egomotion. The importance of egomotion for perception and action has been known since Gibson[110]. There are many computer vision algorithms for these computations and since their predictions, the neural counterparts have also been discovered (see among others[111–113]). In other words, the visual cortical hierarchy includes in its late layers retinotopic, full visual field representations of the observer's translation in the image plane, rotation in the image plane, divergence in and out of the image plane, and deformation or shear in and out of the image plane. In addition, distance estimates due to binocular fixation of points in the visual field are also represented. The impact of this is that if one can visually detect and quantify the elements of affine egomotion, plus distance estimates across the visual field, then one can compute correspondences between objects in successive views. In other words, the self-motion that moves an observer from the current to the next proximal map connects the new proximal to the previous, now transitional map, geometrically. The transitional map is also three-dimensional like the proximal map with explicit links to the egomotion details that connect the map to the current proximal map.

## 18.5 Remembering What Had Been Sensed

The proximal map represents what is being sensed at time $t_{\text{now}}$, the transitional map represents what was sensed just before the proximal at $t_{\text{now}-1}$, and a further subsequent viewpoint would suggest that there may be no overlap at all with what was seen 2 viewpoints back in time. This third viewpoint is now the new proximal map, and the transitional map due to the second viewpoint must now be pushed along in the sensory pathway likely into some form of short-term memory. We term this the distal map. Figure 21 makes the relationships clear.

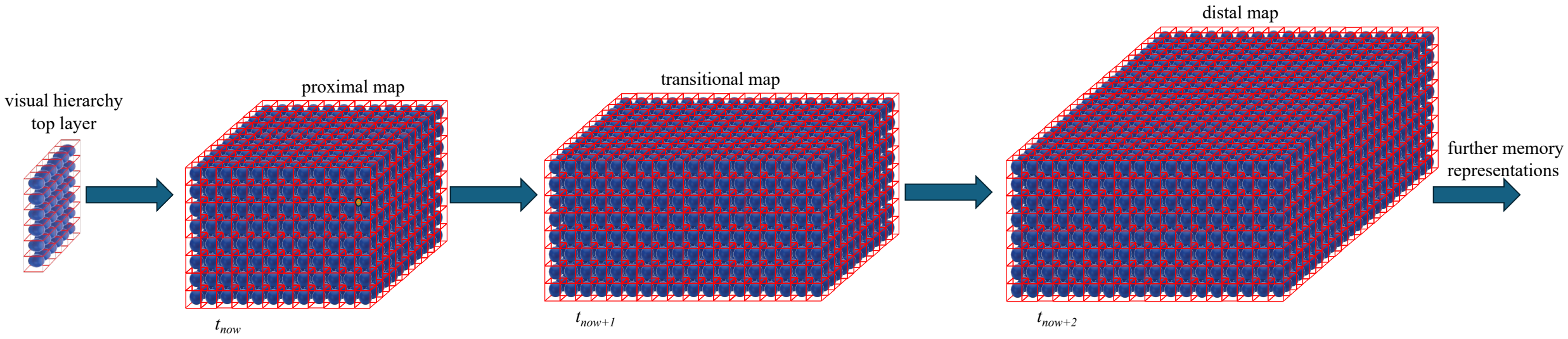

**Figure 21.** Sequence of Spatial Map Transformations. The first transformation, from a retinotopic layer of feature values, creates the proximal map where distance from the viewer is laid out in a 3D grid and thus each set of features is now positioned at its distance from the viewer. The second transformation leads to a physically larger map because it must represent correspondences between temporally adjacent but spatially overlapping maps using visual as well as vestibular and proprioceptive inputs. The third transformation creates the distal map where the transitional map is compacted and stitched to the temporally preceding transitional map. We will not speculate on further transformations other than there must be some.

Earlier, processing time constraints have been mentioned, but along with those there are also space constraints. How much can the HC store? The human hippocampus is a complex of areas of perhaps 25 million neurons in total[114]. In humans, new neurons stop appearing in late adolescence, while in other animals, new hippocampal neurons are found throughout life[115]. These two observations lead to the possibility the hippocampus might not be able to represent all the spaces one ever visits. The alternative is that it represents a local map — local in space and in time. This further means that there must be the ability to save, re-map and connect a temporal sequence of local maps across space and time. In other words, where I am and what I see now are linked to where I was and what I saw. The connection is how did I move from there to here. HC is at top of visual hierarchy (see Felleman & Van Essen[53] for the primate visual cortical hierarchy, and for human, Rolls et al.[116] who describe scene-based representations as input to HC) so it is conceivable that what I see now can be linked to where I am. This seems part of the Redish & Touretzky[28] model, and also in a computational version via loop closure in Milford et al.[37].

Figure 22 illustrates our sailor's moves on the beach and the corresponding stages of mapping just described: proximal, transitional and distal. The figure, a cartoon of the idea, shows that with each viewpoint different aspects of the scene are captured, that successive viewpoints need to enable some correspondences between objects appearing in both views, and that the sailor's movement plays a role in this correspondence. In our figure, the overlap of trees in successive views would make this easily possible, and the two locations might be linked by the change of view action itself, thus recording how the observer achieved that view via a re-mapping of proximal to transitional.

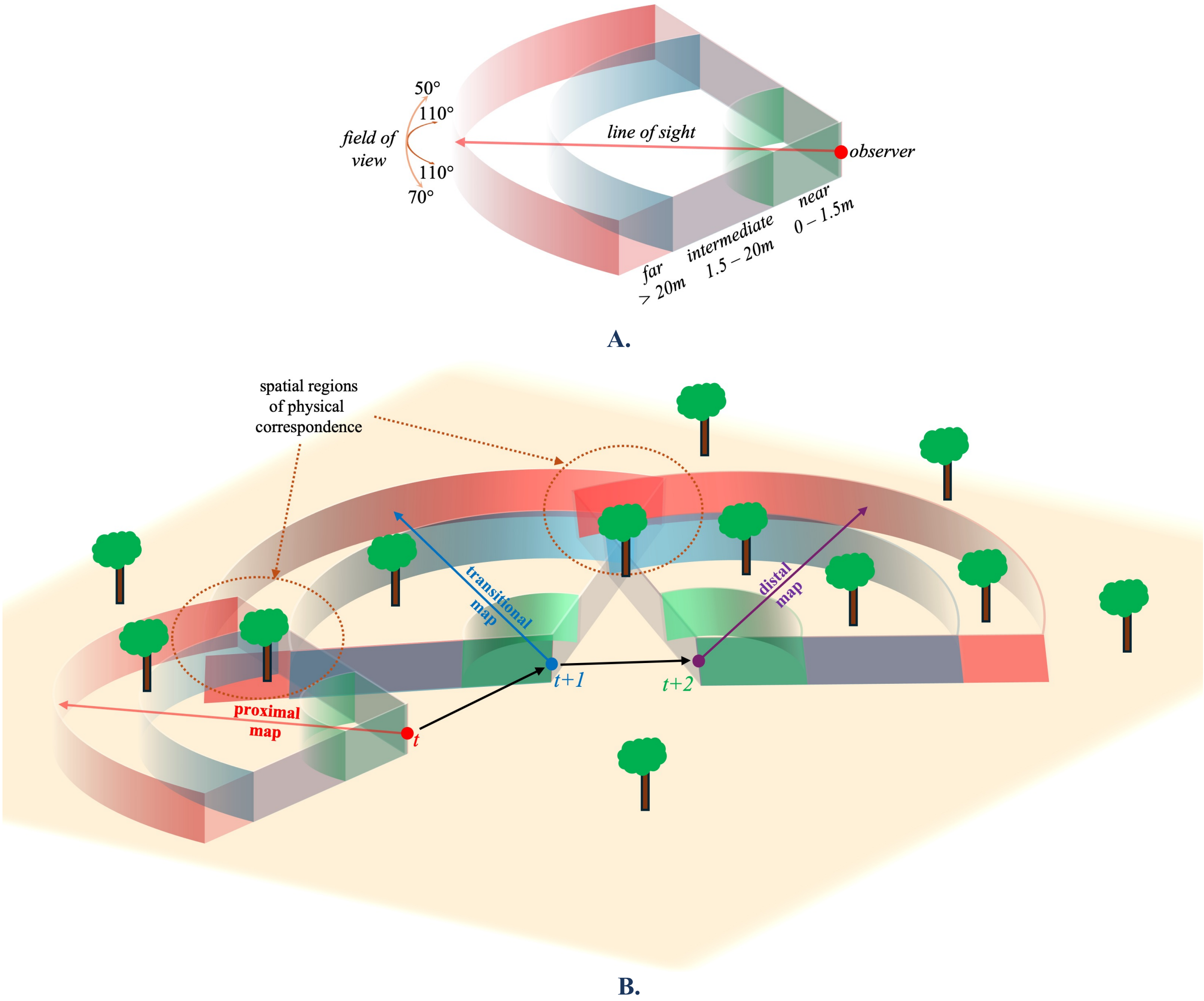

**Figure 22.** The Sailor’s View of the Stages of Spatial Mapping. **A.** This shows the basic characteristics of a single view by our sailor (observer). From each position (red dot) there is a line of sight. From each, he can view a portion of his world as defined by his binocular field of view, whose extent is shown at the far left of the figure. In each, the accuracy of distance measurement, described earlier in the text, is illustrated as near (green), intermediate (blue) and far layers (red) (not to scale). Each measurement is necessarily egocentric. **B.** The figure shows our sailor in three successive positions on the island (red dot at eye/head position $(x_1, y_1, z_1)$ at time t, blue dot at $(x_2, y_2, z_2)$ at time $t+1$ and purple dot $(x_3, y_3, z_3)$ at time $t+2$). The first view leads to the proximal map, i.e., objects and measurements currently in view. From the second view position, there is a new proximal map while the previous one becomes transitional. In other words, at any time t, what is viewed is the proximal map. A transitional map is one where it is possible to make scene element correspondences with the current proximal map. These correspondences are between what was seen and what is currently seen, connected via the intervening eye/head/body changes. It may be that to make accurate correspondences objects need to be directly fixated. By the third view position at $t+2$, the map at time t becomes distal, $t+1$ becomes transitional while the t+2 view is the new proximal map. This illustrates the ongoing process of map building and how different views, defined by position and eye/head pose, need to be connected by the actions that caused them ($(x_1, y_1, z_1) \rightarrow (x_2, y_2, z_2) \rightarrow (x_3, y_3, z_3)$). These are all egocentric; the major differences being how each may be abstracted and the precision with which each is stored to remain within the physical and computational constraints of brain processes.

## 18.6 Managing What Is Being, Has Been, and Had Been, Sensed

The distal map may have the role of further compacting or abstracting these new computations and adding them to the existing long-term memory structures. This would involve bridging the gap between one or more transitional maps and the existing set of distal maps. In this manner, the hierarchical, retinotopic nature of the visual system that provides input to the HC is continued by at least these three new layers, each adding new perceptual detail derived via abstraction and integration of different sources of information, and re-mapping into a new configuration.

The idea of re-mapping has appeared before. It was used by Colby & Duhamel[117] and Duhamel et al.[118] to explain how the representation of space in primate parietal cortex is updated by eye movement plans. Whatever actual mechanism this might require would seem to have the same value in spatial map building. Specifically, it enables the flow from a proximal map to a transitional map to a distal map using eye — but also head and body movement — to encode the link between where I was and where I am in the map as the set of actions that led from the previous state to the current state of our sailor. Such a re-mapping function also plays a role in the eye movement model of Tsotsos et al.[119] and its state-of-the-art realization in Wloka et al.[120].

Sensory flow in the primate and human visual cortex has been shown to be hierarchical for decades; from retina to the most abstract levels of processing, many neural layers have been studied, each seeming to encode increasingly more abstract visual quantities, each in a retinotopic fashion, each abstracting away some detail while preserving others. This structure is necessarily so[121–123] to deal with the overall computational complexity of visual processing. It is not unreasonable then to imagine that map building might proceed similarly. The constant sensory flow that the mapping stages receive is already reduced by the perception systems to a degree that is appropriate for perception tasks. However, this is unlikely to suffice for mapping because next it must enter a memory system that needs to manage all the sensory memories we may keep. In addition to adding in more vestibular and proprioceptive input, likely, more abstraction and loss is also needed and perhaps this too is done gradually, hierarchically, like in perception. We suggest that there are successive layers of abstraction, information gain, information loss, and representational compaction in continuity with the same strategy in visual cortex. One obvious function that benefits from this is answering *have I been here before*, one of our sailor's original questions. This is called loop-closure in robotics, and that community has effective solutions[37]. These solutions are mostly, if not all, based on direct image matching. If the human brain were to use a similar strategy, the representation of those images must be not only very compact but their organization must lead to very easy indexing and matching. Many methods to enable associative memory retrieval or compact encodings have been presented but further consideration of this is left for future work. The same must be true for the proprioceptive and vestibular continuous streams of sensory input since these need to be integrated into the maps. This is an open problem.

The proximal, transitional and distal spatial maps may have similarities to place and grid cell maps; but it seems that such representations in rodents differ from those in humans[4]. The input to the proximal map is based on what is currently seen, that is on the current view, as Rolls[124] and Rolls & O'Mara[2] describe for primates. It might be that our map categories fit human observation but not rodent, but that remains to be further studied.

We note there have been many kinds of memory observed and defined in cognitive science (e.g.,[125,126]): iconic, sensory, episodic, semantic, procedural, short-term, working memory, long-term, and prospective. None of these really fit what we describe here. None typically mention 3D spatial worlds nor reference frames; however, for spatial mapping theories, a reference frame seems necessary. As a result, we suggest an additional kind, Spatial Memory, be perhaps added to the standard list. Spatial Memory includes proximal, transitional and distal components as well as the necessary means to move representations to short-term, working and long-term memories. How exactly all of this might operate would be a valuable avenue of study.

## 18.7 Summary

To summarize, our review has highlighted a wealth of ideas and proposals for how spatial memory may be defined, formalized and realized in both brains and machines. We discovered that some issues are not sufficiently examined and they point us to a novel direction. The computational complexity of the representational side of spatial memory, the geometrical nature of the representation origin and coordinate axes in the human head, the realities of sensory perception especially of distance perception, and the set of tools humans and animals have at their disposal for spatial mapping necessarily being only the set of their senses, lead us to this conjecture. Spatial Memory has a nature distinct from other memory types, in that it is entirely based on an egocentric geometry, and that it may involve three kinds of representations (if not more) that we term proximal, transitional and distal maps. Each may also be part of other memory systems such as short-term memory but there must be a smooth geometrical progression among them to maintain spatial semantics and map connectivity via action.

Shelton & McNamara[127] among others, based on human experimental results, concluded that the distinctions between spatial reference systems, such as egocentric vs.\ allocentric, are false dichotomies. Spatial memories may be allocentric in the sense that the spatial relationships within the environment are coded with respect to a reference system imposed by the perceived structure of the environment, but also egocentric in the sense that these environmental reference systems are defined by egocentric experience. One may use a distal reference point, but it only exists because it was visited and how to get there was encoded. This is exactly our point too.

The eyes would look out on to the scene and the visual system with its first feedforward pass (150ms) would develop a representation of what is seen. Suppose this representation, along with the specific coordinates within the egocentric system, is captured and remembered. This particular view would be constantly changing as the sailor looks at his world. He then stands and the geometry changes; the viewpoint changes and what is perceived visually changes. He looks at a tree ahead of him and begins to move towards it. New images flood through his vision system as do new readings from proprioception. When seated, his perceptual system could only provide distance estimates from his eyes to that tree or its surrounding objects. While moving, he now has depth estimates of that tree and its surroundings that differ, each depending on its own actual position in the world. He can now compare the seated to moving images and determine relative distance among objects with respect to his point of fixation. The allocentric representation arises. He can do this for any point he selects for fixation. Fixation is important in order to ensure the best estimates of disparity, depth and appearance for correspondence matching, because it ensures those computations are made on foveal data. Thus, the allocentric representation is dependent on fixation, but the eye motion between fixations connects successive fixations and provides the metric measurements that lead to the allocentric map. There is no external origin, only a flow of fixation points that each anchor a flow of connected representations that in the end all relate back to the egocentric view our sailor had when he first opened his eyes. The representation is entirely relative. There are no absolute locations anywhere, only relative distance and bearing estimates among all the objects that are fixated and the observer. This points to both a research direction and to how it is constrained. We are essentially proposing that there are no natural allocentric maps and whatever may have been considered allocentric is a human invention of convenience and communication and not the map that is internally created and used.